\documentclass[onefignum,onetabnum]{siamart251216}

\usepackage{lipsum}
\usepackage{amsfonts}
\usepackage{graphicx}
\usepackage{epstopdf}
\usepackage{algorithmic}
\ifpdf
  \DeclareGraphicsExtensions{.eps,.pdf,.png,.jpg}
\else
  \DeclareGraphicsExtensions{.eps}
\fi
\usepackage{amsmath, amssymb}
\usepackage{bm}
\usepackage{bbm}
\usepackage{mathtools}
\usepackage{comment}
\usepackage{booktabs}

\usepackage{enumitem}
\setlist[enumerate]{leftmargin=.5in}
\setlist[itemize]{leftmargin=.5in}

\newsiamremark{remark}{Remark}
\newsiamremark{hypothesis}{Hypothesis}
\crefname{hypothesis}{Hypothesis}{Hypotheses}
\newsiamthm{claim}{Claim}
\newsiamthm{assumption}{Assumption}
\newsiamremark{fact}{Fact}
\crefname{fact}{Fact}{Facts}

\headers{BatchMax Sampling for Low-Rank Factorization}{K. S. Miller}

\title{BatchMax Sampling for Low-Rank Factorization
}

\author{Kevin S. Miller\thanks{Department of Mathematics, Brigham Young University, Provo, UT 
  (\email{ksmiller@mathematics.byu.edu}, \email{lstovall@byu.edu}).}
\and Luke Stovall\footnotemark[1]
}

\usepackage{amsopn}
\DeclareMathOperator{\diag}{diag}

\newcommand{\R}{\mathbb{R}}
\newcommand{\E}{\mathbb{E}}
\newcommand{\PP}{\mathbb{P}}
\newcommand{\Cov}{\operatorname{Cov}}
\newcommand{\tr}{\operatorname{tr}}
\newcommand{\rank}{\operatorname{rank}}
\newcommand{\spann}{\operatorname{span}}
\newcommand{\norm}[1]{\lVert #1 \rVert}

\newcommand{\vect}[1]{\bm{#1}}             

\newcommand{\uv}{\vect{u}}
\newcommand{\vv}{\vect{v}}

\newcommand{\mv}{\vect{m}}
\newcommand{\Proj}{\bm{\Pi}}
\newcommand{\Pc}{\Proj^{\perp}}          
\newcommand{\Popt}{\Phi_r^{\star}}           

\newcommand{\eps}{\varepsilon}
\providecommand{\tr}{\mathrm{tr}}
\newcommand{\lp}{\left(}
\newcommand{\rp}{\right)}

\providecommand{\be}{\bm{e}}
\providecommand{\bf}{\bm{f}}

\providecommand{\bm}{\bm{m}}

\providecommand{\br}{\bm{r}}

\providecommand{\bu}{\bm{u}}

\providecommand{\bx}{\bm{x}}

\providecommand{\bz}{\bm{z}}

\providecommand{\Cb}{\bm{C}}

\providecommand{\Hb}{\bm{H}}
\providecommand{\Ib}{\bm{I}}

\providecommand{\Mb}{\bm{M}}

\providecommand{\Pb}{\bm{P}}

\providecommand{\Rb}{\bm{R}}

\providecommand{\Tb}{\bm{T}}

\providecommand{\Vb}{\bm{V}}

\providecommand{\Xb}{\bm{X}}

\providecommand{\Ccal}{\mathcal{C}}

\providecommand{\Fcal}{\mathcal{F}}

\providecommand{\Scal}{\mathcal{S}}

\DeclareMathOperator*{\argmax}{arg\,max}
\DeclareMathOperator*{\argmin}{arg\,min}

\crefname{assumption}{Assumption}{Assumptions}
\Crefname{assumption}{Assumption}{Assumptions}
\headers{BatchMax Sampling for Low-Rank Factorization}{K. S. Miller and L. Stovall}

\ifpdf
\hypersetup{
  pdftitle={BatchMax Sampling for Low-Rank Factorization},
  pdfauthor={K. S. Miller and L. Stovall}
}
\fi

\begin{document}

\maketitle

\begin{abstract}
Column subset selection approximates a matrix using the span of a small
subset of its columns. We study BatchMax, which draws candidates with
probabilities proportional to squared residual norms and selects the
candidate giving the largest decrease in squared Frobenius error.
This combines adaptive residual sampling (ARS) with greedy scoring
of a small candidate batch. We derive the exact selection law and
prove that the expected one-step gain dominates ARS at a common
state. Deterministic lower bounds on averaged gain factors yield
a sufficient iteration budget for controlling the expected
approximation error. For mutually orthogonal tight frames, we give
an explicit sufficient batch size for strictly smaller expected
squared Frobenius error than ARS after the same number of selections
at a level-boundary target rank. A two-step counterexample clarifies
why local gain dominance alone does not imply smaller final error.
Numerical experiments on kernel, image, audio, and synthetic matrices
show that BatchMax approaches greedy accuracy on several datasets
and even outperforms it on another.
Separate runtime
scaling experiments demonstrate modest overhead relative to ARS
in the tested implementation.
\end{abstract}



\section{Introduction}\label{sec:intro}

Let $\Xb \in \R^{d \times n}$ be a data matrix with columns
$\bx_1,\ldots,\bx_n$. \emph{Column subset selection} approximates
$\Xb$ by its orthogonal projection onto the span of a small set of columns.
For an index set $\Scal\subset[n]$, the squared Frobenius error is
\begin{equation} \label{eq:first}
    \Phi(\Scal) \coloneqq \|\Xb - \Proj_{\Scal} \Xb\|_F^2,
\end{equation}
where $\Proj_{\Scal} \in \R^{d \times d}$ is the orthoprojector onto the span of $\{\bx_i : i \in \Scal\}$. 

Approximating a matrix using its own columns preserves the interpretation of
the selected variables or data points. This viewpoint underlies interpolative
decompositions, CUR factorizations, and column Nystr\"om approximations;
see \cite{martinsson2020randnla}. The natural benchmark is
\begin{equation}
\Popt \coloneqq \min_{\rank(\widehat{\Xb})\leq r}
\|\Xb-\widehat{\Xb}\|_F^2=\sum_{j>r}\sigma_j(\Xb)^2,
\end{equation}
by the Eckart--Young theorem \cite{eckart1936approximation}.
We call $\Scal$ an \emph{$(r,\eps)$ approximation} when
$\Phi(\Scal)\leq(1+\eps)\Popt$. The number of selected columns can exceed $r$.
For a randomized method, we explicitly distinguish this property from its
expected-error analogue, $\E\Phi(\Scal_k)\leq(1+\eps)\Popt$.

Define $\br_i(\Scal)=(\Ib-\Proj_{\Scal})\bx_i$ and the
\emph{gain} $g(i;\Scal)=\Phi(\Scal)-\Phi(\Scal\cup\{i\})$.
Two sequential selection rules motivate our method:
\begin{itemize}
\item \textbf{Adaptive residual sampling (ARS).} Sample $i$ with probability
proportional to $\|\br_i(\Scal)\|_2^2$. This is the column-space form of
randomly pivoted Cholesky (RPCholesky) applied to $\Xb^\top\Xb$
\cite{chen2025rpcholesky}; related adaptive sampling ideas appear in
\cite{deshpande2006volumesampling,deshpande2006adaptive}.
\item \textbf{Greedy selection.} Evaluate every available column and
select a maximizer of $g(i;\Scal)$, as in greedy column subset selection
\cite{farahat2015greedy}. This rule differs from largest-residual selection,
which maximizes $\|\br_i(\Scal)\|_2$ rather than the total objective decrement.
\end{itemize}
ARS has a convenient exact expected-update identity and rigorous error
guarantees \cite{chen2025rpcholesky}. Greedy selection directly optimizes
the next decrease, but evaluating all gains can be expensive. The aim is
to retain much of the benefit of greedy scoring while evaluating only a
few plausible candidates at each step. Residual-weighted proposals give
the following rule:
\begin{center}
\textbf{BatchMax.} \emph{Draw $b$ candidates independently with replacement
from the current ARS distribution, then select a candidate of largest gain.}
\end{center}
At $b=1$ this is ARS. At a fixed state, increasing $b$ brings its selected
gain toward the maximal available gain. The candidate-then-score idea is
also present in greedy $k$-means++ \cite{grunau2022greedy} and in
stochastic-greedy maximization of monotone submodular functions
\cite{mirzasoleiman2015lazier}; blockwise random
pivoting provides a related approach for adaptive matrix approximation
\cite{dong2023robustblockwise}. These analogies motivate the algorithm,
but their guarantees do not directly apply to the projection objective here.

We study whether scoring a small batch of residual-weighted candidates improves approximation quality at modest computational cost. Our analysis and experiments examine when the resulting one-step gain advantage translates into better approximations over several selections.

\subsection{Setup and notation} \label{sub:setup}

We denote matrices with bold capital letters, vectors with bold lowercase
letters, and index sets with calligraphic capitals. Matrix entries and
vector components are unbolded. Write $\Xb = \sum_j \sigma_j \uv_j \vv_j^\top$ for its singular value decomposition, with $\sigma_1 \ge \sigma_2 \geq \cdots \geq 0$. For a target rank $1\leq r\leq\min\{d,n\}$, define $\Pb_r = \Vb_r \Vb_r^\top \in \R^{n \times n}$ as the orthoprojector onto a fixed choice of top-$r$ right singular vectors, and let $\Pb_r^\perp = \Ib - \Pb_r$. Here $[n]=\{1,\ldots,n\}$, $u_+=\max\{u,0\}$, and $\succeq$ denotes the positive-semidefinite order.
 
After $k$ steps the algorithm holds $\Scal_k \subseteq [n]$, $|\Scal_k| = k$; let $\Proj_k$ be the orthoprojector onto $\spann\{\bx_i : i \in \Scal_k\}$ and $\Pc_k := \Ib - \Proj_k$ the projection onto the orthogonal complement. The residual matrix and columns are $\Rb_k := \Pc_k \Xb$ and $\br_i := \Pc_k \bx_i = \Rb_k \be_i$, and selecting column $i$ (with $\br_i \ne 0$) acquires the unit direction $\bz_i := \br_i/\norm{\br_i}_2$:
\begin{equation}\label{eq:update}
\Proj_{k+1} = \Proj_k + \bz_i \bz_i^\top, \qquad \Rb_{k+1} = (\Ib - \bz_i \bz_i^\top)\, \Rb_k.
\end{equation}
We start from $\Scal_0=\varnothing$. Only nonzero residual columns are
eligible for selection; set their gain to zero when the residual vanishes.
Stop when $\Phi(\Scal_k)=0$ and extend the error sequence by zero if needed.
Thus $|\Scal_k|=k$ before termination, and all sampled residual directions
are well defined. Throughout a calculation conditional on a fixed current
state, we may suppress the subscript $k$ on $p,q,g,\br$, and $\bz$.
When the iteration is explicit, $\br_k(i)$ and $\bz_k(i)$ denote the
same residual column and unit direction as $\br_i$ and $\bz_i$ above.
For the analysis, fix the target rank $r$ and split the second-moment
matrix along the spectrum as $\Cb \coloneqq \Xb \Xb^\top = \Hb + \Tb$, with
\begin{equation}\label{eq:headtail}
    \Hb \coloneqq \Xb \Pb_r \Xb^\top = \sum_{j \leq r} \sigma_j^2 \bu_j \bu_j^\top, \quad \Tb \coloneqq \Xb \Pb_r^\perp \Xb^\top = \sum_{j > r} \sigma_j^2 \bu_j \bu_j^\top,
\end{equation}
where we refer to $\Hb$ and $\Tb$ as the head and tail second-moment matrices. We can then define the  $k$th step's corresponding matrices
\begin{equation} \label{eq:headtail-k}
    \Cb_k = \Pc_k \Cb \Pc_k, \quad \Hb_k = \Pc_k \Hb \Pc_k, \quad \Tb_k = \Pc_k \Tb \Pc_k.
\end{equation}

\subsection{Background}
Alternatives to residual sampling include leverage-score sampling, volume
sampling, and deterministic pivoting; these use different information about
the matrix and offer different accuracy and cost tradeoffs
\cite{martinsson2020randnla,deshpande2006volumesampling,musco2017recursivesampling}.
Relative-error reconstruction from selected columns is also studied by
Boutsidis, Drineas, and Magdon-Ismail \cite{boutsidis2014nearoptimal},
who give asymptotically optimal column-selection algorithms in spectral
and Frobenius norms. These results place the $(r,\eps)$ benchmark in the
broader column-selection literature; our focus is the effect of candidate
scoring within a sequential residual sampler.

Greedy methods for related regression and dictionary-selection objectives
have been analyzed using the submodularity ratio
\cite{das2018approximate}. We make no submodularity assumption here, and
our statewise gain comparison does not by itself provide a global greedy
approximation guarantee.

ARS is equivalent to RPCholesky \cite{chen2025rpcholesky} applied to the Gram matrix
$\Xb^\top\Xb$: the two procedures use the same pivot probabilities,
and the residual trace in the Gram formulation equals $\Phi(\Scal_k)$.
The RPCholesky analysis exploits a positive-semidefinite expected
residual update \cite{chen2025rpcholesky}; in our column-space
notation, the corresponding ARS identity is
\[
\E_{p_k}[\bz_k(I)\bz_k(I)^\top\mid\Scal_k]
=\frac{\Cb_k}{\tr\Cb_k}.
\]
For any positive-semidefinite matrix $\Mb$, the expected decrement of
$\tr(\Pc_k\Mb\Pc_k)$ equals $\tr(\Mb\Cb_k)/\tr\Cb_k$.
Thus the same identity governs the expected head and tail decrements
under ARS. BatchMax instead reweights the ARS law according to total
gain; this need not improve either component separately.

Accelerated RPCholesky uses block computations and rejection sampling to
simulate the original pivoting rule more efficiently
\cite{epperly2024embracerejection}. BatchMax instead changes that rule by
scoring the sampled candidates.

Newer analyses of RPCholesky include Epperly's expected- and high-probability
error bounds \cite{epperlyrpc2026} and Divan and Gilles's spectral-decay
bounds for approximate residual sampling \cite{gilles2026}.
The latter allow sampling probabilities bounded above by a constant
multiple of the exact law. BatchMax satisfies $q_k(i)\leq b p_k(i)$,
as proved below. This comparison alone can introduce a factor depending
adversely on $b$, because it does not record that the extra probability
favors larger gains. Applying the likelihood comparison to a length-$k$
pivot path likewise gives the coarse factor $b^k$. The direct gain
comparison below retains the information relevant to the next objective
decrease. We use it in a scalar drift argument and then study a structured
model in which the gain levels persist throughout the trajectory.

\subsection{Contributions}
We investigate when scoring a small batch of residual-weighted
candidates improves approximation quality, and what additional
computational cost this entails. Our contributions are:
\begin{enumerate}[nosep]
\item \textbf{A gain-based analysis of BatchMax.}
We derive the exact selection law and show that BatchMax's expected
one-step gain dominates ARS at every common state.
\Cref{thm:main} translates deterministic lower bounds on averaged
gain factors into an iteration budget for controlling the expected
approximation error. Setting these factors to zero recovers the
corresponding ARS drift bound.

\item \textbf{A strict comparison for orthogonal tight frames.}
We reduce the selection process to remaining-dimension counts and
show that greedy selection is optimal in this model.
\Cref{thm:structured} gives an explicit sufficient batch size for
BatchMax to achieve strictly smaller expected squared Frobenius
error than ARS after the same number of selections at a
level-boundary target rank.

\item \textbf{Numerical evaluation of accuracy and computational cost.}
We compare approximation errors and empirical gain factors on various real-world and synthetic matrices. BatchMax approaches greedy accuracy
on most datasets and outperforms it on Interactions. Separate scaling experiments on
controlled synthetic matrices quantify the modest runtime overhead
relative to ARS in the tested implementation.
\end{enumerate}

\Cref{sec:bm-analysis} develops the gain-based bound and the
orthogonal tight-frame comparison, using a two-step counterexample
to clarify why one-step gain dominance alone does not imply smaller
error over a complete selection trajectory.
\Cref{sec:numerics} complements this analysis with experiments
examining approximation quality and computational cost.
Supporting integral estimates and counterexample calculations
are provided in the appendices.

\section{Analysis of BatchMax} \label{sec:bm-analysis}

We begin by expressing the decrease in projection error in terms of the
selected residual direction in \cref{subsec:gain-identities}, then compare
ARS and BatchMax at a common state in \cref{subsec:batchmax-laws}.
\Cref{subsec:averaged-gain-bound} uses the averaged one-step improvement
to obtain an expected-error bound. The two-step example in
\cref{subsec:failure-greedy} explains why this bound does not establish
a general ordering of algorithmic trajectories. Finally,
\cref{subsec:union-of-subspaces} analyzes orthogonal tight frames,
where persistent gains allow a direct comparison of expected errors
at a level-boundary target rank.

\subsection{Objective decomposition and one-step gains}\label{subsec:gain-identities}

The spectral decomposition in \eqref{eq:headtail} separates the contribution
of the leading $r$ right singular directions from the remaining error.
Since $\Pb_r$ and $\Pb_r^\perp$ are complementary orthoprojectors,
\begin{equation}
    \Phi(\Scal_k) = \|\Pc_k \Xb\|_F^2 = \|\Pc_k \Xb \Pb_r\|_F^2 + \|\Pc_k \Xb \Pb_r^\perp\|_F^2 =: \Phi_{\mathrm{H}}(\Scal_k) + \Phi_{\mathrm{T}}(\Scal_k) 
\end{equation}
Equivalently, using the residual second-moment matrices in \eqref{eq:headtail-k},
\begin{equation}
    \Phi(\Scal_k) = \tr\lp \Cb_k \rp =  \tr\lp \Hb_k \rp +  \tr\lp \Tb_k \rp = \Phi_{\mathrm{H}}(\Scal_k) + \Phi_{\mathrm{T}}(\Scal_k).
\end{equation}
The tail contribution satisfies
$\Phi_{\mathrm{T}}(\Scal_k)\leq\|\Xb\Pb_r^\perp\|_F^2=\Popt$.
Thus $\Phi_{\mathrm{H}}(\Scal_k)\leq\eps\Popt$ is sufficient for an
$(r,\eps)$ approximation. In the proof below, the head/tail split supplies
a lower bound on the ARS gain through a head matrix of rank at most $r$. The
resulting recurrence tracks total expected error; it does not require
BatchMax to improve the head gain separately at each step.

At a nonterminal state $\Scal_k$, recall that
$\br_k(i)=\Rb_k\be_i=\Pc_k\bx_i$. For a nonzero residual column, the
unit vector $\bz_k(i)=\br_k(i)/\|\br_k(i)\|_2$ is orthogonal to the
current selected span. The projector update in \eqref{eq:update} therefore
gives
\begin{align} 
    \Phi(\Scal_{k+1}) &= \|(\Ib - \bz_k(i) \bz_k(i)^\top)\Rb_k\|_F^2 = \|\Rb_k\|_F^2 - \tr\lp \Xb^\top \Pc_k \bz_k(i) \bz_k(i)^\top \Pc_k \Xb  \rp  \nonumber \\
    &= \Phi(\Scal_k) - \bz_k(i)^\top \Cb_k \bz_k(i) \label{eq:gain-zi} \\
    &=: \Phi(\Scal_k) - g_k(i), \label{eq:gain-gki}
\end{align}
Here $g_k(i)$ is the \emph{total gain}: the decrease in the squared
Frobenius error caused by adding column $i$. It is nonnegative because
$\Cb_k$ is positive semidefinite. As in the setup, assign gain zero to
columns whose residual vanishes.

Greedy selection evaluates all columns and chooses
\[
    i_{k+1} \in \argmin_{i \in [n]}\Phi(\Scal_k \cup \{i\}) = \argmax_{i \in [n]} g_k(i),
\]
BatchMax instead draws a batch $\Ccal_k$ of $b$ indices independently
with replacement from the ARS law
$p_k(i)=\|\br_k(i)\|_2^2/\Phi(\Scal_k)$ and chooses
\[
    i_{k+1} \in \argmax_{i \in \Ccal_k} g_k(i).
\]
The next subsection describes how choosing the best candidate changes the
sampling law, and hence the expected gain, at this fixed state.

\subsection{ARS and BatchMax probability distributions}\label{subsec:batchmax-laws}

For a nonterminal state, the ARS law is
\begin{equation} \label{eq:ars-dist}
    p_k(i) = \frac{\|\br_k(i)\|_2^2}{\sum_{j = 1}^n \|\br_k(j)\|_2^2} = \frac{\|\br_k(i)\|_2^2}{\Phi(\Scal_k)}.
\end{equation}
The residual weights cancel the normalization in the gain formula.
The residual outer products sum to $\Cb_k$, so \eqref{eq:gain-zi}
gives the exact ARS expectation
\cite{chen2025rpcholesky,steinerberger2024partialcholesky}:
\begin{equation} \label{eq:ars-exp-gain}
    \E_{p_k}[g_k(I) | \Scal_k] = \sum_{i:p_k(i)>0} \frac{\|\br_k(i)\|_2^2}{\Phi(\Scal_k)}\frac{\br_k(i)^\top \Cb_k \br_k(i)}{\|\br_k(i)\|_2^2}  =  \frac{\tr(\Cb_k^2)}{\Phi(\Scal_k)} = \frac{\tr(\Cb_k^2)}{\tr(\Cb_k)}.
\end{equation}
To relate this identity to the best rank-$r$ error, we use the head/tail decomposition to obtain a lower bound depending only on the current total error and $\Popt$.
\begin{lemma} \label{lemma:ars-lower-bound}
    At a nonterminal state $\Scal_k$, for a target rank $r\geq1$, the expected ARS gain obeys
    \begin{equation}
        \E_{p_k}[g_k(I) | \Scal_k] \geq \frac{(\Phi(\Scal_k) - \Popt)_+^2}{r\Phi(\Scal_k)}.
    \end{equation}
\end{lemma}
\begin{proof}
    The head matrix satisfies $\rank(\Hb_k)\leq r$, and
    $\Cb_k=\Hb_k+\Tb_k$ with both summands positive semidefinite.
    Starting from \eqref{eq:ars-exp-gain},
    \begin{align*}
        \E_{p_k}[g_k(I) | \Scal_k] &= \frac{\tr\lp \Cb_k^2\rp}{\Phi(\Scal_k)} \geq \frac{\tr\lp \Hb_k^2\rp}{\Phi(\Scal_k)} \geq \frac{\tr\lp \Hb_k\rp^2}{r\Phi(\Scal_k)} = \frac{\Phi_{\mathrm{H}}(\Scal_k)^2}{r\Phi(\Scal_k)} \geq \frac{(\Phi(\Scal_k) - \Popt)_+^2}{r\Phi(\Scal_k)},
    \end{align*}
    The first inequality follows from
    $\tr(\Cb_k^2)-\tr(\Hb_k^2)=2\tr(\Hb_k\Tb_k)+\tr(\Tb_k^2)\geq0$.
    The second uses Cauchy--Schwarz and $\rank(\Hb_k)\leq r$.
    Finally, $\Phi(\Scal_k)\leq\Phi_{\mathrm{H}}(\Scal_k)+\Popt$ and
    $\Phi_{\mathrm{H}}(\Scal_k)\geq0$ give the last inequality.
\end{proof}

Let $q_k$ denote the distribution of the index selected by BatchMax at
the same state. Its two steps are:
\begin{enumerate}
    \item \textbf{Sample $b$ candidates via ARS.} Sample $\Ccal_k = (j_1, \ldots, j_b)$ iid from the ARS distribution $p_k$ \eqref{eq:ars-dist}.
    \item \textbf{Select largest gain candidate.} Choose $i_{k+1} \in \argmax_{i \in \Ccal_k} g_k(i)$, with ties resolved as below.
\end{enumerate}
%
\begin{lemma}[Induced law and likelihood ratio]\label{lemma:induced-law}
Fix a nonterminal state and impose a deterministic total order on indices
that first compares gain and then a fixed secondary priority. Relabel the
indices in increasing order, so $g_k(1)\leq\cdots\leq g_k(n)$, and select
the greatest sampled index in this order. With
$F_i=\sum_{j=1}^i p_k(j)$ and $F_0=0$, the selection law is
\[
q_k(i)=F_i^b-F_{i-1}^b.
\]
For $p_k(i)>0$, the ratios $w_k(i)=q_k(i)/p_k(i)$ are nondecreasing
in this order and satisfy $0\leq w_k(i)\leq b$.
\end{lemma}
\begin{proof}
The event that all candidates have ordered index at most $i$ has probability
$F_i^b$. Subtracting the corresponding event for $i-1$ proves the law.
The mean value theorem gives
\[
w_k(i)=\frac{F_i^b-F_{i-1}^b}{F_i-F_{i-1}}=b\xi_i^{b-1},
\qquad \xi_i\in[F_{i-1},F_i].
\]
The intervals are ordered, so the ratios are nondecreasing and at most $b$.
Indices with $p_k(i)=0$ also have $q_k(i)=0$.
\end{proof}
The $F_i$ are cumulative probabilities of the ordered indices, not
necessarily distinct gain thresholds. This distinction matters when gains
tie. Any rule for ties gives the same distribution of selected \emph{gain},
but can give a different distribution of selected indices. With the rule
above, $b=1$ recovers ARS, and as $b\to\infty$ the law concentrates on the
highest-priority maximal-gain index having positive ARS probability.
It need not become uniform on the maximizers.

For the next comparison, only the selected gain matters. It is the maximum
of the $b$ candidate gains, so its expectation cannot be smaller than that
of one ARS draw. The following proof also records the exact difference in
terms of the gain distribution.
\begin{lemma} \label{lemma:bm-geq-ars}
    Suppose the current index set is $\Scal_k \subset [n]$ and $p_k$ and $q_k$ are the ARS and BatchMax distributions, respectively. Then, we have that
    \begin{equation} \label{eq:lemma-bm-geq-ars}
        \E_{q_k}[g_k(I) | \Scal_k] \geq \E_{p_k}[g_k(I) | \Scal_k].
    \end{equation}
\end{lemma}
\begin{proof}
    Conditional on $\Scal_k$, let $J_1,\ldots,J_b$ be independent draws from $p_k$ and set $G_j=g_k(J_j)$. The selected gain is $\max_{1\leq j\leq b}G_j$. If $F_k$ is the common gain CDF, then
    \[
        \PP(\max(G_1, \ldots, G_b) \leq t) = \PP(G_1 \leq t)^b = F_{k}(t)^b.
    \]
    All gains are nonnegative. Applying the tail-integral identity
    $\E[Y]=\int_0^\infty\PP(Y>t)\,dt$ to the selected gain and to one
    candidate gain gives
    \begin{align}
        \E_{q_k}[g_k(I) | \Scal_k] - \E_{p_k}[g_k(I) | \Scal_k] &= \E[\max(G_1, G_2, \ldots, G_b)] - \E[G_1 ]\\
        &= \int_0^\infty \PP(\max(G_1, \ldots, G_b) > t)\,dt - \int_0^\infty \PP(G_1 > t)\,dt \\
        &= \int_0^\infty (1 - F_{k}(t)^b) - (1 - F_{k}(t)) \,dt \\
        &= \int_0^\infty (F_{k}(t) - F_{k}(t)^b) \,dt \\
        &\geq 0,
    \end{align}
    The last inequality uses $0\leq F_k(t)\leq1$ and $b\geq1$.

\end{proof}

\subsection{Expected-error bound from averaged gains}\label{subsec:averaged-gain-bound}

We now turn the one-step comparison into an iteration bound.
For $b>1$, the difference in \cref{lemma:bm-geq-ars} is strictly positive
exactly when the gain is nonconstant on the positive-probability support.
Indeed, in that case there is positive probability that a later candidate
has a larger gain than the first. Thus variation in gains determines
whether the comparison is strict at a given state.

To quantify the improvement, define the nonnegative statewise factor
$\alpha(\Scal_k)$ by
\[
\E_{q_k}[g_k(I)\mid\Scal_k]
=(1+\alpha(\Scal_k))\E_{p_k}[g_k(I)\mid\Scal_k].
\]
At a terminal state set both expected gains and this factor to zero.
The statewise factor depends on the selected set. To obtain a deterministic
recurrence for expected error, we instead use lower bounds on the ratio of
the gains averaged over the states reached by BatchMax.
Let $\E_k$ denote this outer expectation after $k$ selections.
\begin{hypothesis}[Averaged gain factors]\label[hypothesis]{hyp:alpha-gains}
For each $k\geq0$ in the horizon of interest, let $\alpha_k\geq0$ be a
deterministic number such that
\begin{equation}\label{alpha_def}
\E_k\E_{q_k}[g_k(I)\mid\Scal_k]
\geq(1+\alpha_k)\E_k\E_{p_k}[g_k(I)\mid\Scal_k].
\end{equation}
\end{hypothesis}
Both inner expectations in \eqref{alpha_def} are evaluated at the same
state $\Scal_k$, and both outer expectations use the distribution of
BatchMax states. The ARS expectation is therefore a comparison of the
available next steps, rather than an average over a separate ARS run.

Zero is always an admissible choice of $\alpha_k$. A positive choice is
possible when $b>1$ and states with nonconstant gains occur with positive
probability. When the denominator is positive, the largest admissible
value is the ratio of the two averaged gains minus one; it need not equal
$\E_k[\alpha(\Scal_k)]$. The theorem below records how quantitative lower
bounds on these factors reduce the sufficient iteration budget.

\begin{theorem}[Expected-error bound]\label{thm:main}
Let $1\leq r<\rank(\Xb)$, $0<\eps<1$, and
$\eta=\Popt/\|\Xb\|_F^2>0$. Suppose \cref{hyp:alpha-gains} holds for
$0\leq t<k$. Then BatchMax satisfies
$\E[\Phi(\Scal_k)]\leq(1+\eps)\Popt$ whenever
\begin{equation}\label{eq:main-budget}
k+\sum_{t=0}^{k-1}\alpha_t
\geq\frac r\eps+r\log\frac1{\eps\eta}-r\eta.
\end{equation}
If the initial error already meets the target, no selections are required.
\end{theorem}

\begin{remark}[Interpretation and scope]
The cumulative quantity $k+\sum_{t=0}^{k-1}\alpha_t$ assigns a contribution
of $1+\alpha_t$ to step $t$, compared with the unit contribution when
$\alpha_t=0$. This is a comparison
of sufficient bounds derived from the same drift argument. It is not a
coupling of trajectories, a pathwise error guarantee, or a claim of
improvement over the strongest known ARS bound. The factors may depend on
the distribution of states reached by BatchMax; the proof requires that
they be deterministic, not that they be independent of those distributions.
If $\Popt=0$, every eligible selection increases the selected span by one,
so exact recovery occurs within $\rank(\Xb)$ steps; the displayed logarithmic
bound is not used in that case.
\end{remark}

\begin{samepage}
\Cref{fig:theory_curves} illustrates how gain factors enter the drift-based
bound. Curves obtained by substituting empirical estimates are
diagnostics, rather than rigorously certified bounds unless the estimates
are established lower bounds for \eqref{alpha_def}. Both expectations in
that equation use the same distribution of BatchMax states; no comparison
of independently evolving ARS and BatchMax trajectories is assumed.

\begin{figure}[H]
\centering
\begin{minipage}{0.48\textwidth}
\centering
\includegraphics[width=\linewidth]{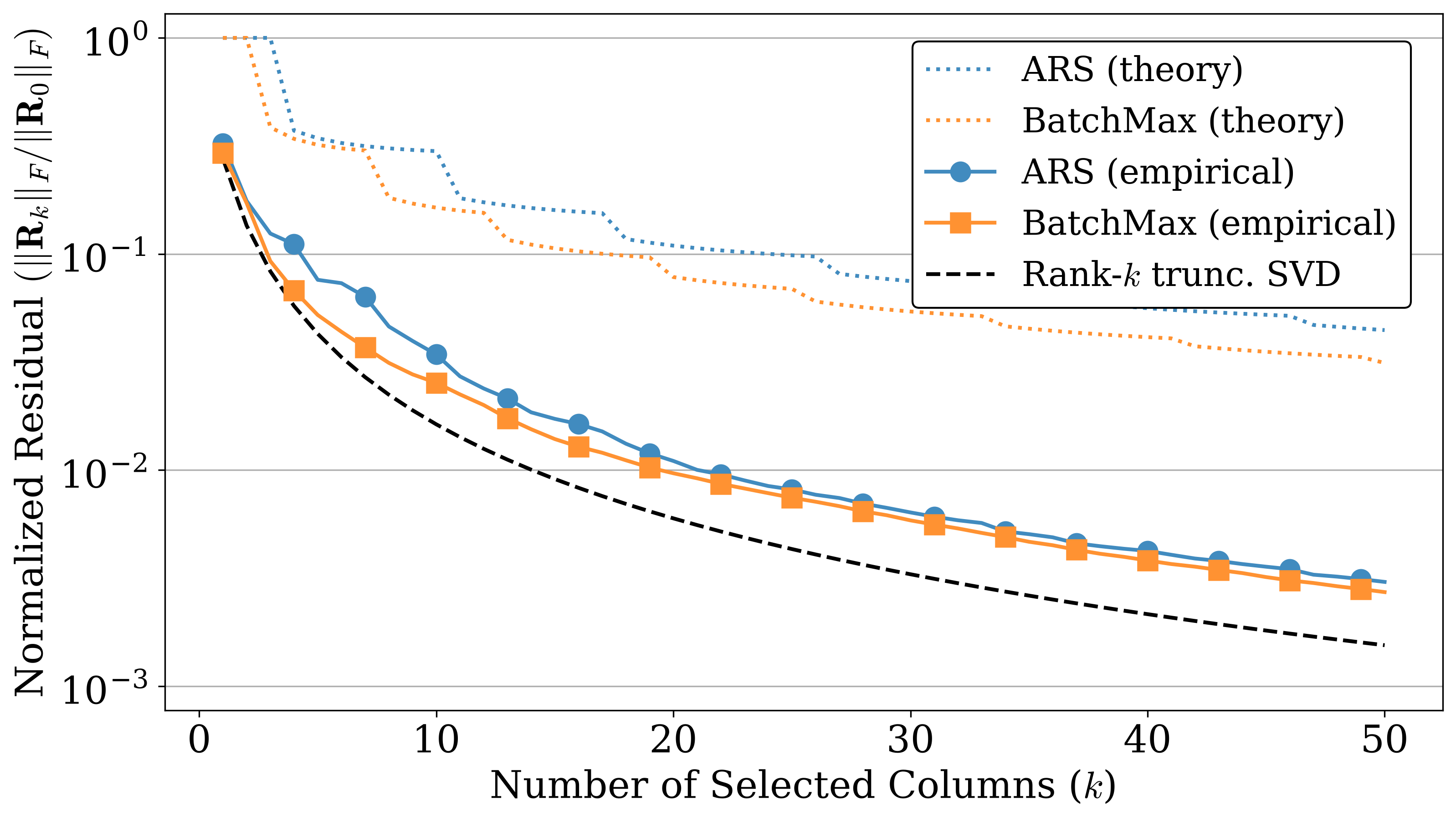}
\end{minipage}
\hfill
\begin{minipage}{0.48\textwidth}
\centering
\includegraphics[width=\linewidth]{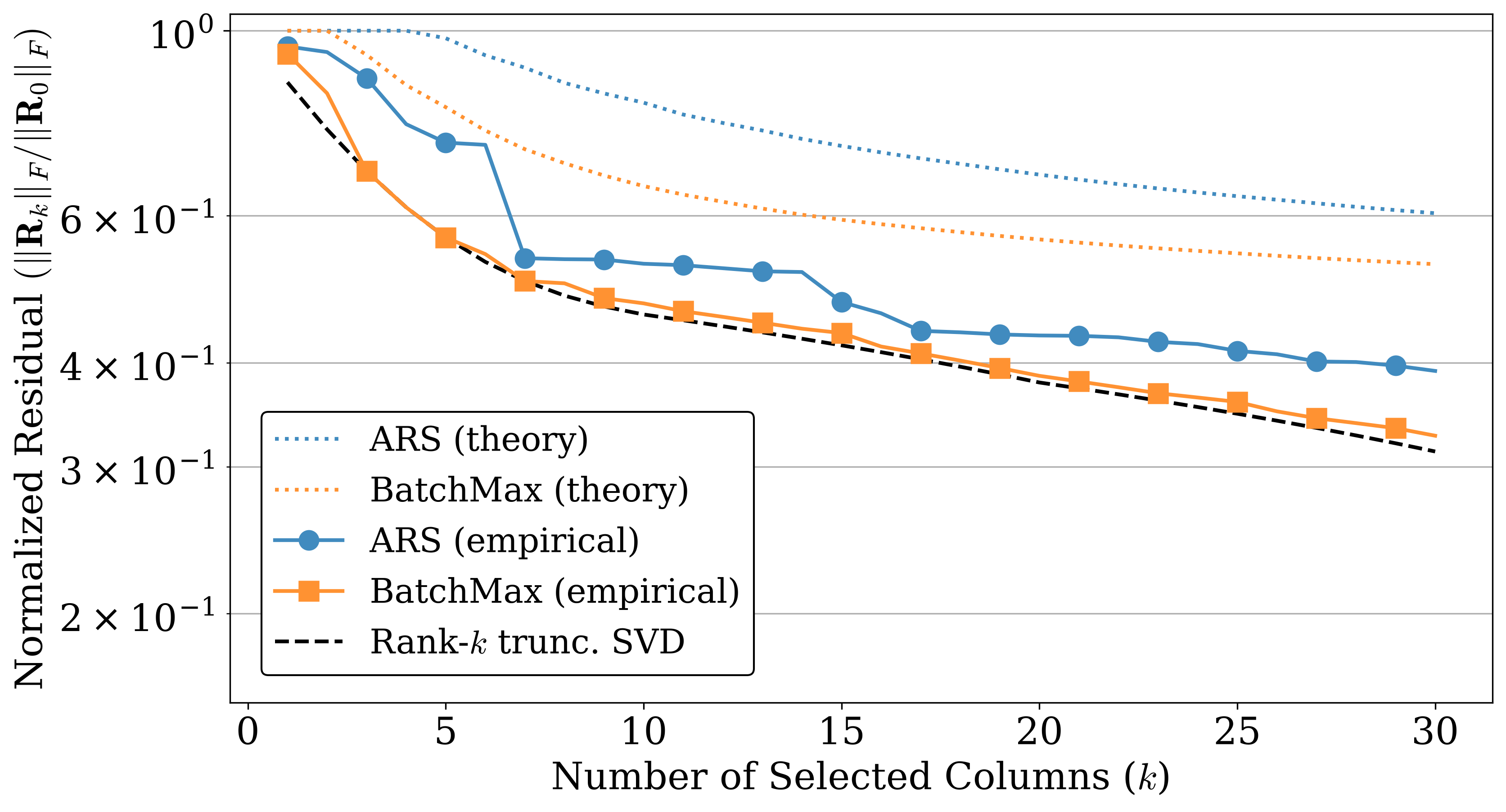}
\end{minipage}
\caption{Drift-based bounds and empirical performance on synthetic polynomial-decay data (left) and orthogonal tight-frame data (right). Normalized residuals $\|\Rb_k\|_F/\|\Xb\|_F$ are plotted against the number of selected columns $k$. Dotted curves show bounds minimized over target ranks $r\leq k$; empirical curves with markers show a single run per method. BatchMax uses $b=10$ on the left and $b=5$ on the right. Its dotted curves substitute empirical estimates of $\widehat{\alpha}_j$ into the bound, so they are diagnostics rather than certified expected-error guarantees.}
\label{fig:theory_curves}
\end{figure}
\end{samepage}

The proof uses a scalar comparison to measure the cumulative progress
provided by the factors $1+\alpha_k$. Its reciprocal-drift potential is
the standard device used in variable-drift analysis; see
\cite{lengler2020drift}. Here we apply it to a deterministic
recurrence for expected error, rather than directly to a random hitting
time. We state the comparison first.

\begin{lemma}[Scalar drift budget]\label{lemma:hitting-time}
Let $a>0$, $r>0$, $\eps>0$, and let $(x_k)$ be a nonincreasing real
sequence with $x_0>\eps a$. Suppose that, whenever $x_k>\eps a$,
\begin{equation}\label{eqn:recurr-relation}
x_{k+1}\leq x_k-c_k\frac{x_k^2}{r(x_k+a)},\qquad c_k>0.
\end{equation}
Then $x_k\leq\eps a$ once
\[
\sum_{t=0}^{k-1}c_t\geq
r\left(\log\frac{x_0}{\eps a}+\frac1\eps-\frac a{x_0}\right).
\]
\end{lemma}
\begin{proof}
Set $f(x)=x^2/[r(x+a)]$, which is strictly increasing for $x>0$, and
$\Psi(h)=\int_h^{x_0}1/f(x)\,dx$ for $h>0$.
If $x_k>\eps a$, monotonicity of the sequence implies every preceding
iterate is also above the target. Hence for $t<k$,
\[
\Psi(x_{t+1})-\Psi(x_t)
=\int_{x_{t+1}}^{x_t}\frac{dx}{f(x)}
\geq\frac{x_t-x_{t+1}}{f(x_t)}\geq c_t.
\]
Telescoping gives $\Psi(x_k)\geq\sum_{t<k}c_t$, whereas
$x_k>\eps a$ implies
\[
\Psi(x_k)<\Psi(\eps a)
=r\left(\log\frac{x_0}{\eps a}+\frac1\eps-\frac a{x_0}\right).
\]
This contradicts the stated budget. If the target is crossed earlier,
monotonicity preserves the conclusion; $\Psi$ is never evaluated at a
nonpositive iterate.
\end{proof}

\begin{proof}[Proof of \cref{thm:main}]
Write $a=\Popt$, $M_k=\E\Phi(\Scal_k)$, and $M_0=\|\Xb\|_F^2$.
We first obtain a recurrence for $M_k$, then apply the scalar lemma to
its excess above $a$. The tower property, \cref{hyp:alpha-gains}, and
\cref{lemma:ars-lower-bound} yield
\[
M_{k+1}\leq M_k-\lp\frac{1+\alpha_k}{r}\rp
\E\left[\frac{(\Phi(\Scal_k)-a)_+^2}{\Phi(\Scal_k)}\right].
\]
Define the integrand as zero when $\Phi=0$.
The function $u\mapsto(u-a)_+^2/u$, extended by zero at $u=0$,
is convex on $[0,\infty)$: it is zero on $[0,a]$, has second
derivative $2a^2/u^3$ above $a$, and its first derivatives agree at $a$.
Jensen's inequality gives
\begin{equation}\label{eq:exp-inequality}
M_{k+1}\leq M_k-(1+\alpha_k)\frac{(M_k-a)_+^2}{rM_k}.
\end{equation}
If the initial error meets the target, the conclusion is immediate.
Otherwise, consider the excess $x_k=M_k-a$. Before it reaches $\eps a$,
\eqref{eq:exp-inequality} has the form required by
\cref{lemma:hitting-time}, with $c_k=1+\alpha_k$ and $x_0=M_0-a$.
The sequence $M_k$ is nonincreasing because every selection decreases
the projection error. The sufficient budget from the lemma is
\[
r\left(\log\frac{M_0-a}{\eps a}+\frac1\eps-\frac a{M_0-a}\right).
\]
For fixed $a$, the function $x\mapsto\log(x/(\eps a))-a/x$ is
increasing on $(0,\infty)$. Replacing $M_0-a$ by $M_0$ therefore
gives the larger, simpler sufficient budget in \eqref{eq:main-budget}.
\end{proof}

\subsection{A two-step limitation of greedy and BatchMax}\label{subsec:failure-greedy}
The preceding theorem uses an ARS gain comparison at each state reached
by BatchMax. It does not order the errors of two algorithms after the
same number of selections. The following example makes this distinction
concrete: the best first-step decrease can prevent selection of the best
two-column subset. It also shows why a larger candidate batch need not
improve the final expected error.

\paragraph{Setup}
Consider the matrix

\[
\Xb=\begin{bmatrix}
1&0&\varepsilon&\varepsilon\\
0&1&\varepsilon&\varepsilon\\
0&0&\varepsilon^2&-\varepsilon^2
\end{bmatrix},\qquad 0<\varepsilon<1/\sqrt{2}.
\]

Here $\varepsilon$ is a parameter of this example, unrelated to the
accuracy tolerance in \cref{thm:main}. We select $k=2$ columns.
For the local notation in this example, let $\Rb(\Scal)=(\Ib-\Proj_{\Scal})\Xb$, where $\Proj_{\Scal}$
projects onto the span of the selected columns indexed by $\Scal$.
Thus $\|\Rb(\Scal)\|_F^2=\Phi(\Scal)$, and $\Rb_j$ denotes the residual after
$j$ selections.

There are six possible pairs of selected columns. We group them into three types: $\{1,2\}$, $\{3,4\}$, and the four mixed pairs formed by choosing one column from each of these two sets. By symmetry, all four mixed pairs have the same squared Frobenius residual $\Phi_{mix} \coloneqq (\varepsilon^2+4\varepsilon^4)/(1+\varepsilon^2)$. The table summarizes the squared residuals for the three pair types.

\vspace{6pt}
\begin{center}
\begin{tabular}{@{}lc@{}}
\toprule
Final pair type & Squared residual \(\norm{\Rb(\Scal)}_F^2\) \\
\midrule
\(\{1,2\}\)    & \(2\varepsilon^4\) \\
Any mixed pair & \(\Phi_{mix}\) \\
\(\{3,4\}\)    & \(1\) \\
\bottomrule
\end{tabular}
\end{center}
\vspace{6pt}

Since $2\varepsilon^4<\Phi_{mix}<1$ for $0<\varepsilon<1/\sqrt{2}$, $\{1,2\}$ is the unique optimal pair.

\subsubsection{Greedy}
Greedy chooses the largest available gain at each step. For this matrix,
the first-step and second-step choices favor different pair types.

As shown in Appendix~\ref{app:failure-mode-details}, selecting column $3$ or $4$ gives a strictly smaller first-step squared residual than selecting column $1$ or $2$. Greedy therefore selects column $3$ or $4$ first. At the second step, adding column $1$ or $2$ gives squared residual $\Phi_{mix}<1$, while completing $\{3,4\}$ gives squared residual $1$. Thus greedy returns a mixed pair with squared residual $\Phi_{mix}$.

\subsubsection{BatchMax}
For BatchMax, the outcome depends on which pair types appear in the
two candidate batches. Conditioning on the first selected column gives
an exact expression for the expected error after two steps.

\paragraph{Sampling probabilities}
For fixed $\varepsilon$, the quantities $\rho_j=\rho_j(\varepsilon)$,
$j\in\{0,1,3\}$, are deterministic probabilities. We suppress the
$\varepsilon$-dependence in the formulas below.

Let $\rho_0$ be the probability that a first-step draw belongs to $\{1,2\}$. By symmetry, we can take column $1$ as the representative first selection from $\{1,2\}$ and column $3$ as the representative first selection from $\{3,4\}$. Conditional on selecting column $1$ first, let $\rho_1$ be the probability that a second-step draw misses column $2$. Conditional on selecting column $3$ first, let $\rho_3$ be the probability that a second-step draw is column $4$. Appendix~\ref{app:failure-mode-details} gives

\[
\rho_0=\frac{1}{(1+\varepsilon^2)^2},\qquad
\rho_1=\frac{2(\varepsilon^2+\varepsilon^4)}
        {1+2\varepsilon^2+2\varepsilon^4},\qquad
\rho_3=\frac{8\varepsilon^4}{2+2\varepsilon^2+8\varepsilon^4}.
\]

\paragraph{Final pair probabilities}
Conditioning on whether the first selected column lies in $\{1,2\}$ or $\{3,4\}$ gives the probabilities below. A mixed pair can arise from either case, so its probability is the sum of the two contributions.

\vspace{6pt}
\begin{center}
\begin{tabular}{@{}ll@{}}
\toprule
Final pair type & Probability \\
\midrule
\(\{1,2\}\) & \(\rho_0^b(1-\rho_1^b)\)\\
A mixed pair & \(\rho_0^b\rho_1^b+(1-\rho_0^b)(1-\rho_3^b)\)\\
\(\{3,4\}\) & \((1-\rho_0^b)\rho_3^b\)\\
\bottomrule
\end{tabular}
\end{center}
\vspace{6pt}

\paragraph{Expected squared residual}
Multiplying the residuals in the first table by the probabilities in the
second table gives

\begin{align*}
\E[\norm{\Rb_2}_F^2]
&=2\varepsilon^4\rho_0^b(1-\rho_1^b)
+M\bigl[\rho_0^b\rho_1^b+(1-\rho_0^b)(1-\rho_3^b)\bigr]
+(1-\rho_0^b)\rho_3^b\\
&=M-(M-2\varepsilon^4)\rho_0^b(1-\rho_1^b)
+(1-M)(1-\rho_0^b)\rho_3^b.
\end{align*}

For fixed $\varepsilon$, the numbers $\rho_0,\rho_1,\rho_3$ lie strictly between zero
and one. The displayed expectation therefore converges to the greedy
squared residual $M$ as $b\to\infty$.

For fixed $b$ and $\varepsilon$ small, we have

\[
\rho_0^b=1-2b\varepsilon^2+O(\varepsilon^4),\quad
\rho_1^b=O(\varepsilon^{2b}),\quad
\rho_3^b=O(\varepsilon^{4b}).
\]

When $b=1$, $\rho_1=2\varepsilon^2+O(\varepsilon^4)$, so the mixed-pair probability is $4\varepsilon^2+O(\varepsilon^4)$. For fixed $b\ge2$, it is $2b\varepsilon^2+O(\varepsilon^4)$. In both cases, the optimal pair contributes $2\varepsilon^4+O(\varepsilon^6)$ to the expectation, and the $\{3,4\}$ term is $O(\varepsilon^6)$. Using $M=\varepsilon^2+O(\varepsilon^4)$ gives

\[
\E[\norm{\Rb_2}_F^2]=
\begin{cases}
6\varepsilon^4+O(\varepsilon^6), & b=1
\quad\text{(ARS)},\\
(2+2b)\varepsilon^4+O(\varepsilon^6), & \text{fixed } b\ge2.
\end{cases}
\]

For every fixed batch size $b$, the expected squared residual of BatchMax matches the order of the optimal squared residual $2\varepsilon^4$ as $\varepsilon\to0$. For sufficiently small $\varepsilon$, ARS ($b=1$) has a strictly smaller expected squared residual than BatchMax with any fixed $b\ge3$ and a strictly smaller squared residual in expectation than greedy. BatchMax with $b=2$ has the same leading term as ARS and improves on it by
$5\varepsilon^6+O(\varepsilon^8)$ in expectation; the higher-order
comparison follows from \cref{eq:counterexample-small-b}.

\subsection{Orthogonal tight frames: An exact reduced model}\label{subsec:union-of-subspaces}
The counterexample shows that a large immediate gain can leave less
favorable choices for later steps. We now consider a model in which the
gains within each spectral level persist after selection. Orthogonality
prevents a choice in one subspace from affecting the others, and tightness
makes the gain constant along every remaining direction within a level.
This structure allows an explicit sufficient batch size for a strict
expected-error improvement over ARS at a level-boundary target rank.

\begin{assumption}[Orthogonal tight frames]\label[assumption]{assump:tight-frame}
Partition the columns of $\Xb$ into matrices $\Xb_\ell$ whose columns lie
in mutually orthogonal subspaces $W_\ell$ of dimension $d_\ell\geq1$.
With $\Proj_{W_\ell}$ the orthoprojector onto $W_\ell$, assume
\begin{equation}\label{eqn:tight-frame-ell}
\Xb_\ell\Xb_\ell^\top=\lambda_\ell\Proj_{W_\ell},
\qquad \lambda_1>\lambda_2>\cdots>\lambda_L>0.
\end{equation}
\end{assumption}
The identity in \eqref{eqn:tight-frame-ell} says that each block's frame
operator is a scalar multiple of the identity on its span, the defining
tight-frame property; see \cite{benedetto2003finite} for background on
finite tight frames. The orthogonality between blocks is an additional
assumption of the present model.
Let $m=\sum_{\ell=1}^L d_\ell=\rank(\Xb)\leq n$.
The number of columns $n$ may greatly exceed $m$; the reduced state
will count unspanned dimensions rather than individual data columns.
At step $k$, let $m_k(\ell)$ be the dimension of the unspanned part of
$W_\ell$. Collect these scalar counts in the vector
$\mv_k=(m_k(1),\ldots,m_k(L))^\top$. Because selected columns belong to mutually orthogonal levels,
their selected span splits across those levels. The residual projector
within $W_\ell$ is $\Proj_{W_\ell}-\Proj_k^{(\ell)}$, where
$\Proj_k^{(\ell)}$ projects onto the span of the selected columns in that
level. The residual second-moment matrix is
\[
\Cb_k=\sum_{\ell=1}^L
\lambda_\ell(\Proj_{W_\ell}-\Proj_k^{(\ell)}).
\]
The second-moment matrix on the remaining part of each level is still a scalar
multiple of its projector. In particular, for a nonzero residual from
level $\ell$, the unit vector
$\bz=(\Ib-\Proj_k)\bx/\|(\Ib-\Proj_k)\bx\|_2$ therefore has
gain $\bz^\top\Cb_k\bz=\lambda_\ell$. Selecting it reduces
$m_k(\ell)$ by one and leaves the other counts unchanged. Moreover,
\begin{equation}\label{eqn:Xl-residuals}
\sum_{\bx\text{ in level }\ell}\|(\Ib-\Proj_k)\bx\|_2^2
=\lambda_\ell m_k(\ell).
\end{equation}
Consequently, with $m_0(\ell)=d_\ell$,
\begin{equation}\label{eqn:tight-frame-objective}
\Phi(\mv_k)=\sum_{\ell=1}^L\lambda_\ell m_k(\ell),
\qquad
\PP_p(\text{level }\ell\mid \mv_k)
=\frac{\lambda_\ell m_k(\ell)}{\Phi(\mv_k)}.
\end{equation}
For BatchMax, writing $D_\ell=\sum_{j=\ell}^L
\lambda_j m_k(j)/\Phi(\mv_k)$ and $D_{L+1}=0$, the probability of selecting
level $\ell$ is $D_\ell^b-D_{\ell+1}^b$. Thus objective trajectories
depend only on the $L$ remaining-dimension counts. This reduction does
not identify the original columns with a fixed orthogonal basis.

\paragraph{Greedy selection is optimal}
List the $m$ positive eigenvalues of $\Cb$, with multiplicity, as
$a_1\geq\cdots\geq a_m>0$: each $\lambda_\ell$ occurs $d_\ell$ times.
Greedy exhausts the largest remaining level first. For every $0\leq r\leq m$,
its residual equals
\[
\Phi_r^{\mathrm{G}}=\sum_{i=r+1}^m a_i=\Popt.
\]
The last equality follows from the singular-value benchmark; tightness
ensures that a fresh column direction remains available until each level
is exhausted. The $m$ eigenvalue copies are bookkeeping slots for gains,
not $n$ individually labeled data columns.

Fix a level boundary $1\leq J<L$ and target
$r=\sum_{\ell\leq J}d_\ell$, so $a_r=\lambda_J>\lambda_{J+1}=a_{r+1}$.
Call a selection \emph{bad} if it comes from a level $\ell>J$.
Let $N_r^{(b)}$ count bad selections among the first $r$ steps.
Exactly $N_r^{(b)}$ head dimensions then remain unselected. Set
\[
\Delta=\lambda_1-\lambda_L,
\qquad \delta=\lambda_J-\lambda_{J+1}>0.
\]
Relative to greedy, each bad choice replaces one of the missing head
gains by a selected tail gain. Each such difference is at least the
boundary gap $\delta$ and at most the full spread $\Delta$. Therefore
\[
\delta N_r^{(b)}\leq\Phi(\mv_r^{(b)})-\Popt
\leq\Delta N_r^{(b)}.
\]
In particular,
\begin{align}
\E\Phi(\mv_r^{\mathrm{BM}})&\leq\Popt+\Delta\E N_r^{(b)},\label{eqn:BM-upperbound}\\
\E\Phi(\mv_r^{\mathrm{ARS}})&\geq\Popt+\delta\E N_r^{(1)}.\label{eqn:ARS-lowerbound}
\end{align}
Our task is now to upper bound the BatchMax count and lower bound the
ARS count strongly enough to separate these two error estimates. The
factors $\Delta$ and $\delta$ must be retained: comparing the counts alone
would not suffice when they differ.

\paragraph{BatchMax upper bound}
For the filtration $\Fcal_k$ generated by the first $k$ selections, put
\[
A_k=\sum_{\ell\leq J}\lambda_\ell m_k(\ell),\qquad
B_k=\sum_{\ell>J}\lambda_\ell m_k(\ell),\qquad
\Phi_0=A_0+B_0.
\]
Here $B_0=\Popt>0$. Every remaining head candidate has larger gain
than every tail candidate. Thus a bad choice occurs precisely when all
$b$ draws come from the tail. Before step $k+1$, at least $r-k$ head
dimensions remain, each of weight at least $\lambda_J$, whereas tail
energy can only decrease. Hence $A_k\geq\lambda_J(r-k)$ and $B_k\leq B_0$,
which gives
\[
\PP(\text{step }k+1\text{ bad}\mid\Fcal_k)
=\left(\frac{B_k}{A_k+B_k}\right)^b
\leq\left(1+\frac{\lambda_J}{B_0}(r-k)\right)^{-b}.
\]
Summing the indicators of bad choices, taking expectations, and
reindexing with $t=r-k$ yields
\begin{equation}\label{eqn:BM-NR-bound}
\E N_r^{(b)}\leq\sum_{t=1}^r(1+at)^{-b}
<\frac1{a(b-1)},\qquad a=\lambda_J/B_0,\quad b>1.
\end{equation}
For integer $b\geq2$ and $r\geq2$, \cref{lemma:integral-bound} also gives
\[
\E N_r^{(b)}<R(b),\quad
R(b)=\min\left\{\frac{B_0}{\lambda_J(b-1)},
\kappa_r(a)(1+a)^{-b}\right\},\ \ 
\kappa_r(a)=1+(r-1)\frac{1+a}{1+ar}.
\]
If $r=1$, use the exact sum $(1+a)^{-b}$ in place of this strict
two-term bound. In all cases the excess error upper bound includes the
factor $\Delta$, and tends to zero as $b\to\infty$.

\paragraph{ARS lower bound}
For ARS define $P_k=B_k/(A_k+B_k)$ for $0\leq k\leq r-1$.
This process is a submartingale over this horizon. The drift reflects
the separation of the weights: head selections remove larger weights,
increasing the remaining tail fraction, while tail selections remove
smaller weights. The calculation below shows that the first effect
dominates after averaging under ARS. Write
$S=A_k+B_k$. If level $j\leq J$ is selected, its change is
$\lambda_jB_k/[S(S-\lambda_j)]$; if level $i>J$ is selected, its change is
$-\lambda_iA_k/[S(S-\lambda_i)]$. Weighting by the level probabilities
$m_k(\ell)\lambda_\ell/S$ and pairing head and tail terms gives,
for $0\leq k\leq r-2$,
\[
\E[P_{k+1}-P_k\mid\Fcal_k]
=\frac1S\sum_{j\leq J,\ i>J}
\frac{m_k(j)m_k(i)\lambda_j\lambda_i(\lambda_j-\lambda_i)}
{(S-\lambda_j)(S-\lambda_i)}\geq0.
\]
Only terms with both counts positive need be included; their denominators
are positive. If $B_k=0$, the process stays zero on the remaining horizon.
Thus $\E P_k\geq P_0=B_0/\Phi_0$, and
\begin{equation}\label{eqn:ARS-Nr-bound}
\E N_r^{(1)}=\sum_{k=0}^{r-1}\E P_k\geq\frac{rB_0}{\Phi_0}.
\end{equation}

The two count estimates now give a direct error comparison. The
sufficient batch size below makes the upper bound on BatchMax's excess
error no larger than the lower bound on ARS's excess error, with strictness
coming from the integral estimate.

\begin{theorem}[Strict improvement for orthogonal tight frames]\label{thm:structured}
Under \cref{assump:tight-frame}, at the level-boundary rank $r$ above,
BatchMax has strictly smaller expected squared Frobenius residual than ARS if its integer
batch size satisfies
\begin{equation}\label{eqn:cond-b-orthog-tightframe}
b\geq1+\left\lceil\frac{\Delta\Phi_0}
{r\lambda_J\delta}\right\rceil.
\end{equation}
\end{theorem}
\begin{proof}
Combining \eqref{eqn:BM-upperbound}--\eqref{eqn:ARS-Nr-bound} gives
\[
\E\Phi(\mv_r^{\mathrm{BM}})
<\Popt+\frac{\Delta B_0}{\lambda_J(b-1)}
\leq\Popt+\frac{\delta rB_0}{\Phi_0}
\leq\E\Phi(\mv_r^{\mathrm{ARS}}).
\]
The integral estimate is strict, so the conclusion remains strict when
the batch-size inequality holds at equality.
\end{proof}
The first part of the bound $R(b)$ gives the simple condition above.
For $r\geq2$, its exponentially decreasing term gives the alternative
sufficient condition
\[
b\geq\max\left\{2,\left\lceil
\frac{\log\!\left(\Delta\Phi_0 \kappa_r(a)/(\delta rB_0)\right)}
{\log(1+a)}\right\rceil\right\}.
\]
\begin{remark}[Dependence on the spectrum]
The first sufficient batch size grows with the total spectral spread
$\Delta$ and total energy $\Phi_0$, and decreases with the boundary gap
$\delta$, the smallest head level $\lambda_J$, and $r$, when the other
quantities are held fixed. A small boundary gap makes this sufficient condition
conservative. Changing $r$ generally also changes the boundary and the
other parameters, so the formula does not imply monotonicity in $r$
across targets. Rescaling all levels leaves both batch-size conditions
unchanged. Both conditions are sufficient rather than necessary; as
$b\to\infty$, BatchMax approaches the optimal greedy residual in this model.
\end{remark}

\section{Numerics}\label{sec:numerics}

We examine three questions: (i) how accurately BatchMax approximates the
matrix after a given number of column selections, (ii) how its empirical
one-step gain advantage evolves during selection, and (iii) how its runtime
compares with ARS and greedy selection. 
The code for the numerical experiments is available in a GitHub repository:
\href{https://github.com/lcstovall/adaptive-low-rank}{\texttt{https://github.com/lcstovall/adaptive-low-rank}}.

The accuracy comparisons show a range of behavior. BatchMax approaches
greedy accuracy on several datasets, while Interactions illustrates that
greedy selection can be less effective over a longer trajectory.
YearPredictionMSD retains a visible gap between BatchMax and greedy.
The runtime measurements assess the cost of candidate evaluation in the
tested implementation.

\subsection{Experimental Setup}\label{subsec:experimental-setup}
For an input matrix $\Xb\in\mathbb R^{d\times n}$, we compare errors relative
to $\Rb_0=\Xb$. The reported metric is the normalized residual
$\|\Rb_k\|_F/\|\Rb_0\|_F$ (see \cref{sub:setup}). The comparison methods are:
\begin{itemize}
\item \textbf{Adaptive residual sampling (ARS).}
Select a column with probability proportional to its squared residual
norm \eqref{eq:ars-dist}.
\item \textbf{BatchMax.}
Draw candidate columns independently with replacement from
\eqref{eq:ars-dist}, then select the candidate giving the largest decrease
in squared Frobenius residual error.
\item \textbf{Greedy.}
Evaluate all available columns and select the one giving the largest
decrease in squared Frobenius residual error.
\item \textbf{Greedy++.}
Draw a candidate batch uniformly without replacement, then select the
candidate giving the largest decrease in squared Frobenius residual error.
\item \textbf{Random selection.}
Select columns uniformly at random without replacement.
\end{itemize}
BatchMax and Greedy++ therefore use the same candidate-scoring criterion
but different proposal distributions.

The accuracy comparisons use $10$ independent random seeds for each
randomized method. Curves show mean residual errors and, where displayed, shading indicates
one standard deviation. Greedy is deterministic and has a single curve.
Greedy++ uses $b=10$ in every residual comparison where it is included.
BatchMax uses $b=10$ for the kernel and image datasets, and $b=5$ for
YearPredictionMSD and the synthetic tight-frame comparison. The gain-factor
experiments vary the BatchMax candidate count as indicated in the
individual panels. For the norm-ratio metric, the optimal rank-$k$
reference is $\sqrt{\Phi_k^\star}/\|\Xb\|_F$.

For a nonzero input matrix, the squared-error analysis and the norm-ratio
plots are related by
\begin{equation}\label{eq:norm-ratio-bound}
e_k:=\frac{\|\Rb_k\|_F}{\|\Xb\|_F}=\frac{\|\Rb_k\|_F}{\|\Rb_{0}\|_F},\qquad
\E[e_k]\leq\sqrt{\E[e_k^2]}
=\frac{\sqrt{\E[\Phi(\Scal_k)]}}{\|\Xb\|_F}.
\end{equation}
Thus a valid upper bound on expected squared error gives a bound on mean
norm error after taking its square root and normalizing. Mean norm error
and root mean squared error are different summaries of the trials.

\paragraph{Empirical gain factors}
The right panels examine the relative one-step gain advantage associated
with \cref{hyp:alpha-gains}. The population quantity represented by the
empirical comparison is the ratio of averaged gains minus one:

\begin{equation} \label{alpha_plot}
\alpha=
\frac{\mathbb{E}_k[\mathbb{E}_{q_k}[g_k(I)\mid \Scal_k]]}
{\mathbb{E}_k[\mathbb{E}_{p_k}[g_k(I)\mid \Scal_k]]}-1.
\end{equation}

The inner expectations compare the ARS and BatchMax laws at the same
selected set $\Scal_k$. The outer expectation $\E_k$ averages over states
reached after $k$ BatchMax steps. Thus the ARS term is a comparison of
the next available gains at a BatchMax state, rather than an average of
gains along a separately evolving ARS trajectory.

For the numerical comparison, let $\widehat{\alpha}$ denote the estimate
of \eqref{alpha_plot} formed from the mean BatchMax and ARS gains across
random seeds, minus one. The right panels report these estimates for
three candidate counts. We reserve $\alpha_k$ for the deterministic
lower bounds in \cref{hyp:alpha-gains}. The empirical estimates
are positive throughout the reported experiments. Their magnitudes and
evolution describe the size of the local advantage; finite-trial estimates
do not themselves supply deterministic lower bounds for \cref{thm:main}.
The states reached also depend on the batch size, so comparisons between
curves involve both the candidate count and its resulting state distribution.

\subsection{Kernel matrix and real-world data sets}\label{sub:realworld}

We first consider a constructed interaction matrix and four data matrices.
For each example, the left panel compares approximation errors and the
right panel shows the empirical gain factors. The matrix orientation
determines whether a selected column represents an image, a pixel
location, a song, or a point in a spatial grid.

\paragraph{Interactions}
This example represents inverse-distance interactions between two
$50\times50$ spatial grids. The matrix has $d=n=2500$ and scalar entries
$X_{ij}=1/\|\vect{s}_i-\vect{t}_j\|_2$, where $\vect{s}_i$ belongs to the left grid and
$\vect{t}_j$ to the right grid. Specifically, let
$x_a=-1+2(a-1)/99$ for $1\leq a\leq100$ and
$y_b=(b-1)/49$ for $1\leq b\leq50$. The left grid consists of
$(x_a,y_b)$ with $a\leq50$, and the right grid uses $a\geq51$;
within each grid, $y_b$ varies fastest in the point ordering. The gap
between the nearest grid columns is $2/99$, and the kernel values have
no additional scaling. A selected column represents a right-grid point
and its interactions with the left grid. Such matrices model the
off-diagonal kernel blocks compressed in scientific computing.

\begin{figure}[htbp]
\centering
\begin{minipage}{0.48\textwidth}
\centering
\includegraphics[width=\linewidth]{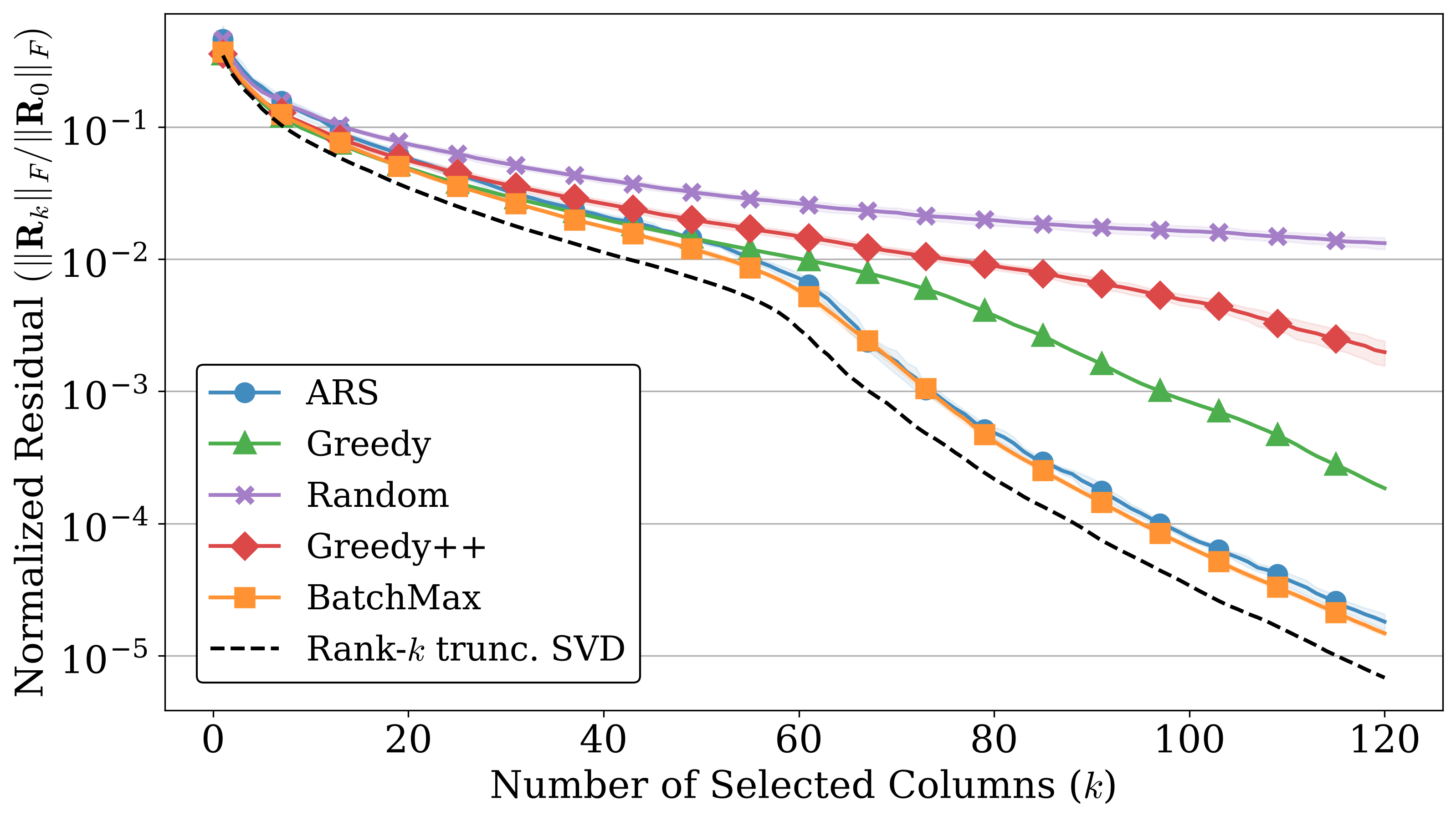}
\end{minipage}
\hfill
\begin{minipage}{0.48\textwidth}
\centering
\includegraphics[width=\linewidth]{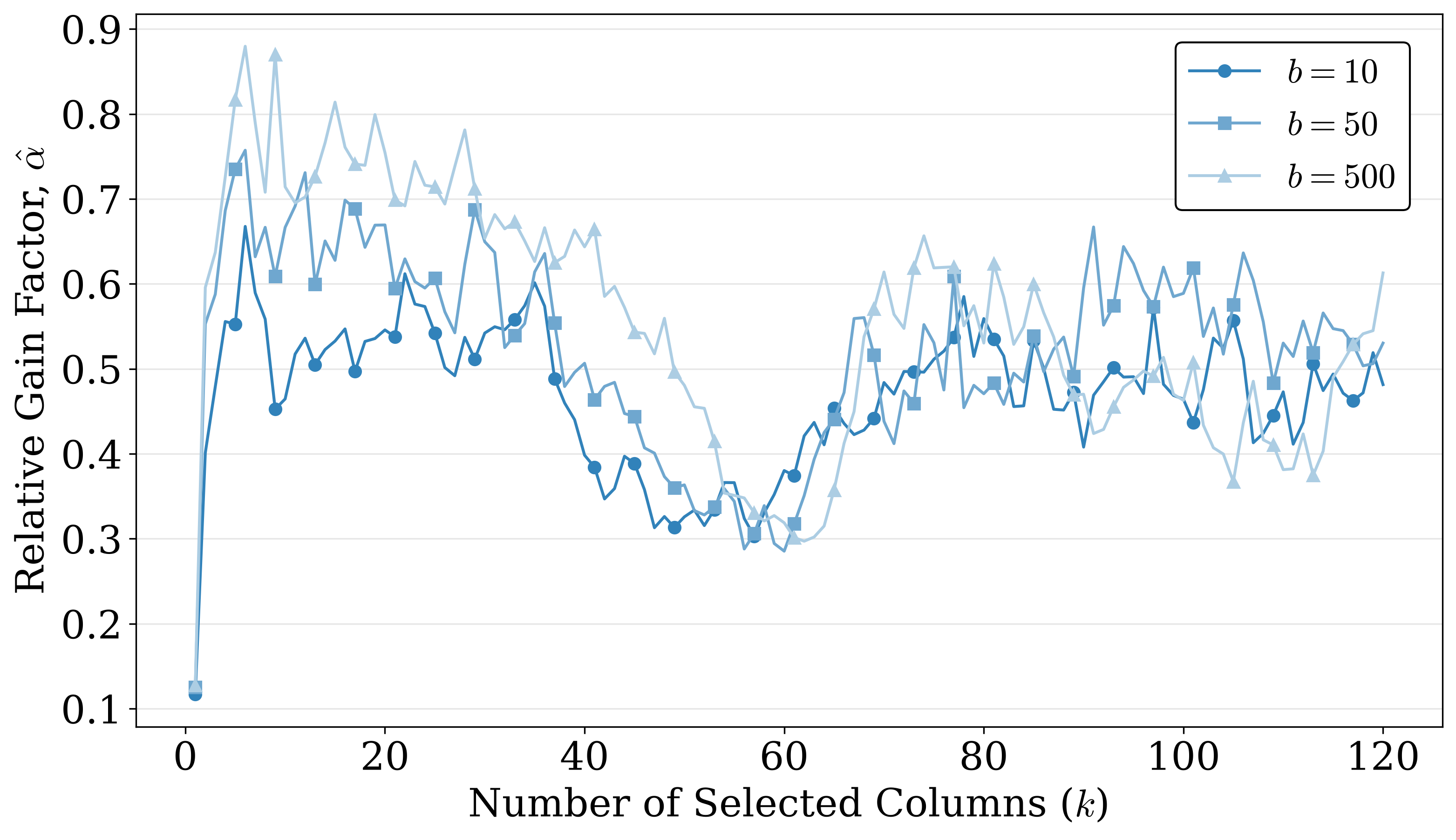}
\end{minipage}
\caption{Normalized residual error (left) and empirical gain estimates $\widehat{\alpha}$ for candidate batch sizes of $10$, $50$, and $500$ (right) on the Interactions dataset. BatchMax and ARS achieve substantially smaller residuals than greedy at larger numbers of selected columns, with BatchMax providing a modest improvement over ARS. The empirical gain estimates $\widehat{\alpha}$ remain positive for all three batch sizes.}
\label{fig:interactions}
\end{figure}

In the left panel of \cref{fig:interactions}, BatchMax and ARS achieve
the smallest errors among the column-selection methods, with a modest
advantage for BatchMax. Their decay follows the truncated-SVD reference
more closely than the other methods. Greedy initially performs comparably
but falls behind as more columns are selected; Greedy++ and random
selection finish with larger residuals. This behavior illustrates the
limitation discussed in \cref{subsec:failure-greedy}: maximizing the next
decrease need not minimize the error after several selections. The plot
does not by itself establish that the counterexample's specific mechanism
is responsible for the observed behavior.

The empirical gain factors fluctuate throughout the run, and larger
batches do not consistently yield larger values. This does not conflict
with the fixed-state gain comparison: the different batch sizes generate
different distributions of selected sets.

\paragraph{MNIST}
The MNIST matrix \cite{lecun1998mnist} contains all $70000$ grayscale
images of handwritten digits from the OpenML \texttt{mnist\_784} dataset.
Each image has $28\times28$ pixels. We use $d=784$ and $n=70000$, so each
column is a vectorized image and the algorithms select images.

\begin{figure}[htbp]
\centering
\begin{minipage}{0.48\textwidth}
\centering
\includegraphics[width=\linewidth]{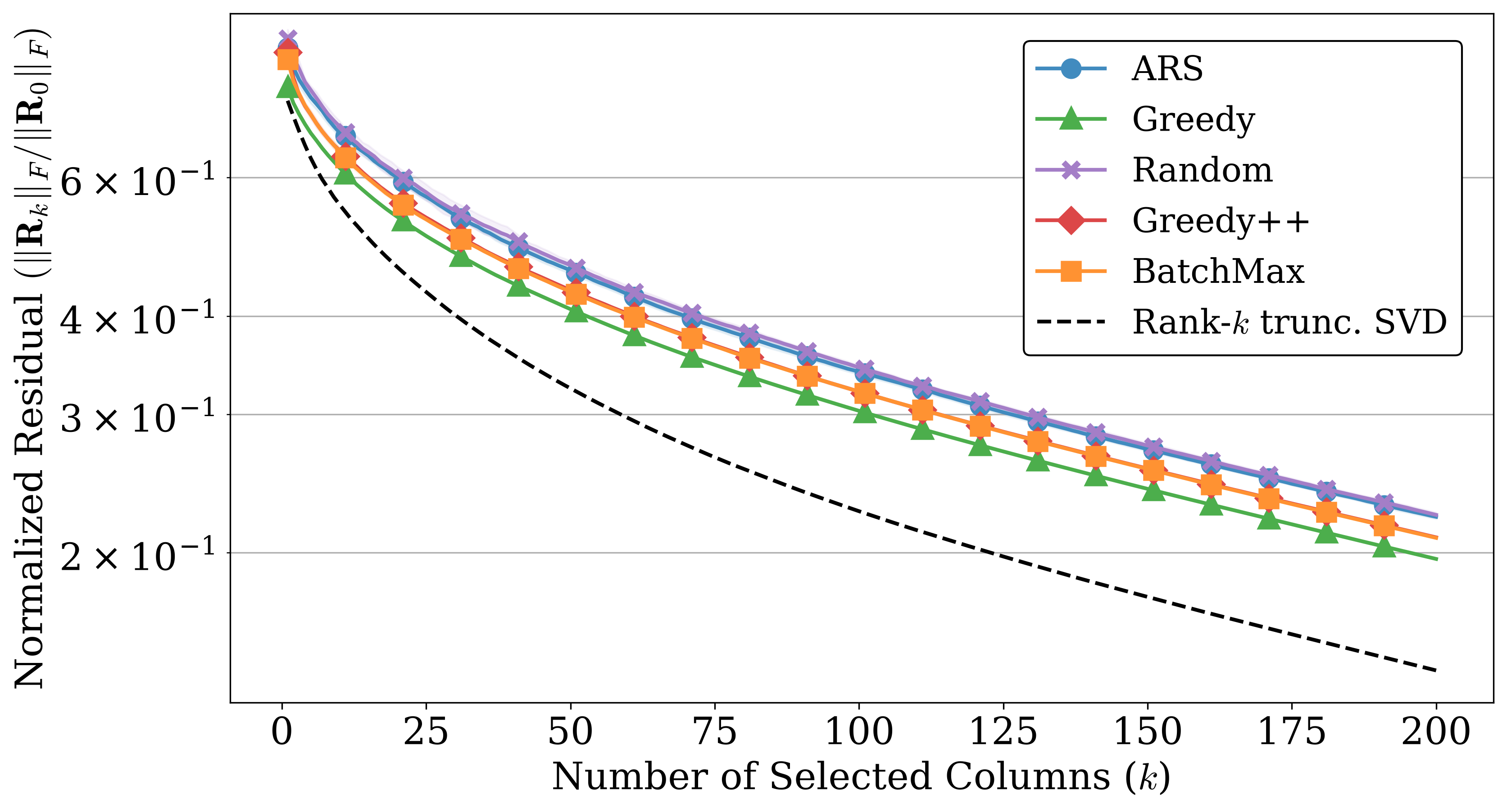}
\end{minipage}
\hfill
\begin{minipage}{0.48\textwidth}
\centering
\includegraphics[width=\linewidth]{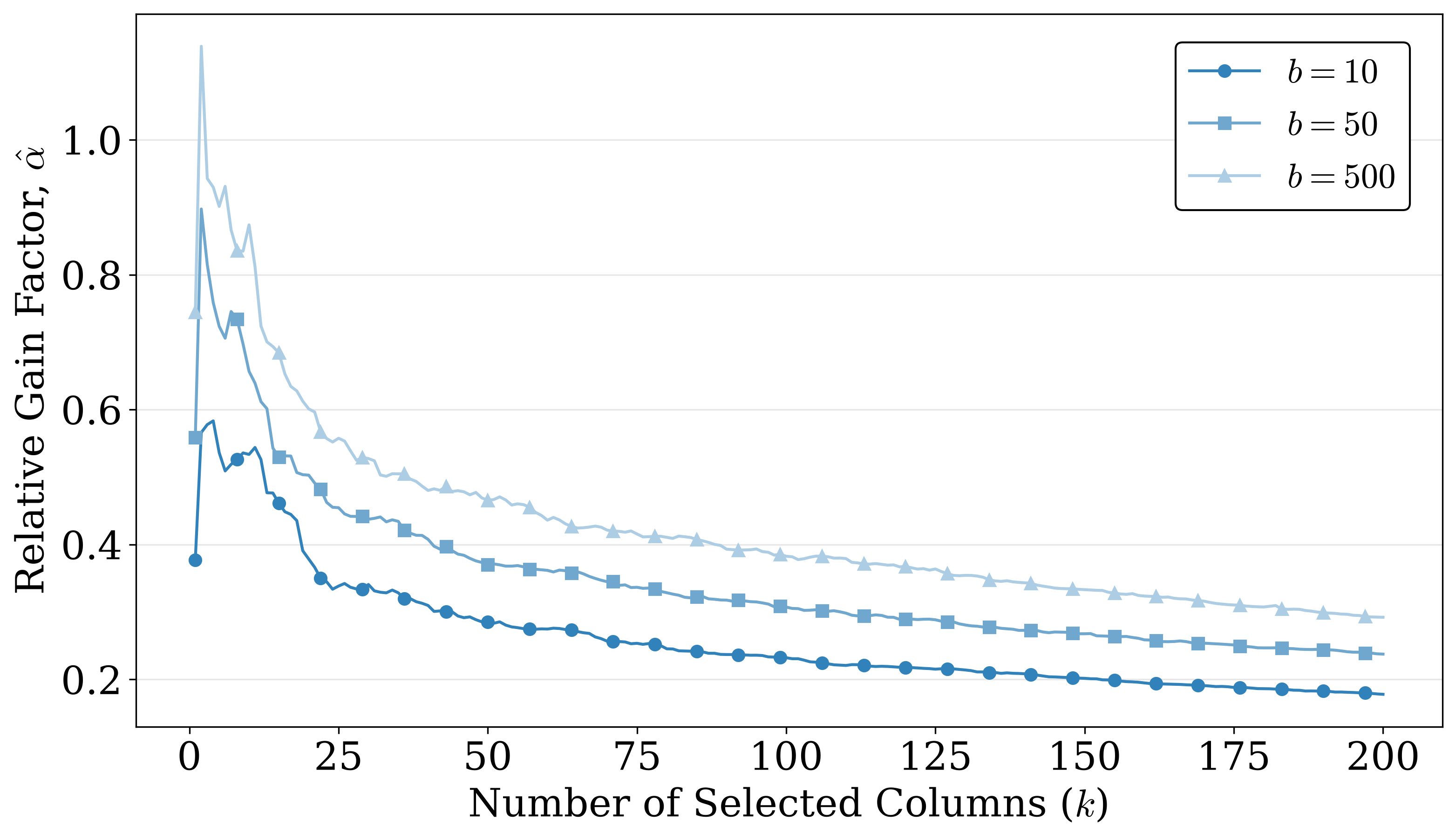}
\end{minipage}
\caption{Normalized residual error (left) and empirical gain estimates $\widehat{\alpha}$ for candidate batch sizes of $10$, $50$, and $500$ (right) on MNIST. BatchMax improves on ARS, while greedy achieves the smallest residuals among the column-selection methods. The empirical gain estimates $\widehat{\alpha}$ remain positive and increase with batch size, but generally decrease as more columns are selected.}
\label{fig:mnist}
\end{figure}

In \cref{fig:mnist}, all residuals decrease steadily with the number of
selected columns. Greedy gives the smallest column-selection errors;
BatchMax and Greedy++ have similar errors and improve on ARS and random
selection. The separation between methods is smaller than for Interactions,
and all remain above the truncated-SVD reference. The gain factors are
larger for larger candidate batches and generally decrease with $k$,
indicating a smaller relative one-step advantage later in the run.

\paragraph{COIL20}
We use all $1440$ processed $128\times128$ grayscale COIL20 images
\cite{nene1996coil20}, depicting $20$ objects viewed from different
orientations, as distributed. Each image is converted to floating-point
pixel values and flattened, without additional preprocessing.
Images form the rows of $\Xb\in\R^{1440\times16384}$, so each selected
column represents one pixel location across all images.

\begin{figure}[htbp]
\centering
\begin{minipage}{0.48\textwidth}
\centering
\includegraphics[width=\linewidth]{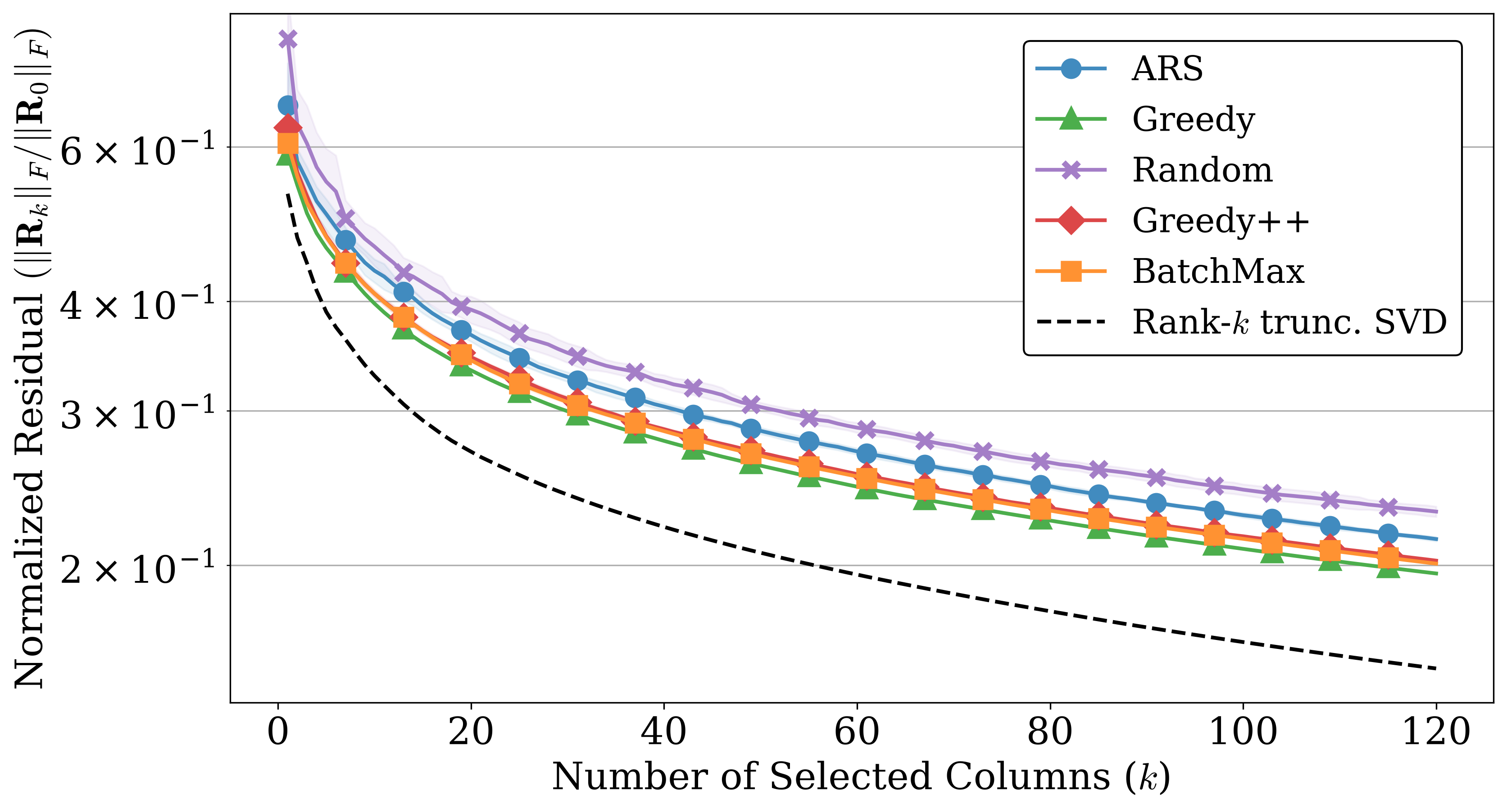}
\end{minipage}
\hfill
\begin{minipage}{0.48\textwidth}
\centering
\includegraphics[width=\linewidth]{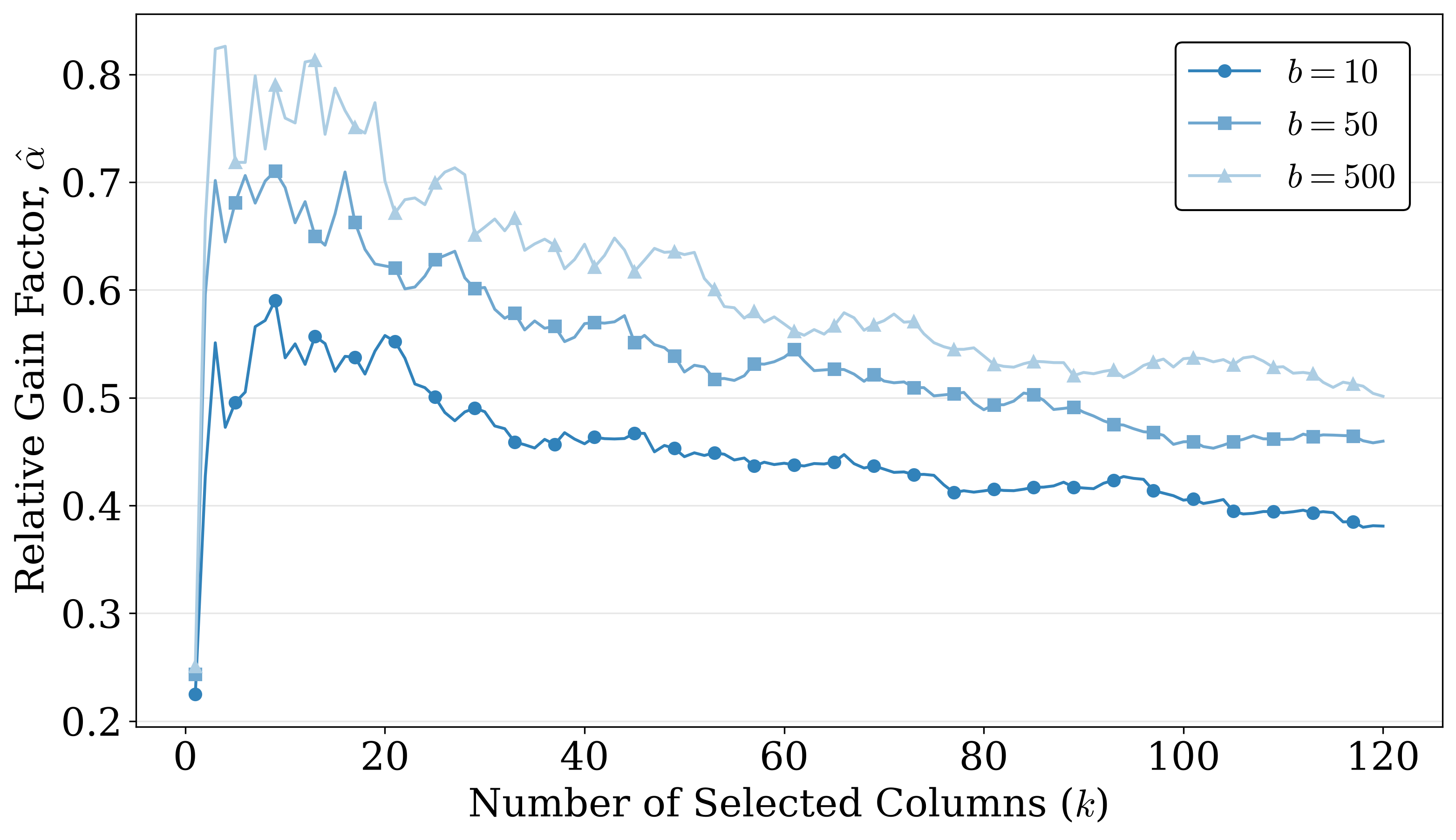}
\end{minipage}
\caption{Normalized residual error (left) and empirical gain estimates $\widehat{\alpha}$ for candidate batch sizes of $10$, $50$, and $500$ (right) on COIL20. BatchMax closely tracks greedy and Greedy++, improving on ARS. The empirical gain estimates $\widehat{\alpha}$ remain positive and are generally larger for larger candidate batches.}
\label{fig:coil20}
\end{figure}

In the left panel of \cref{fig:coil20}, BatchMax and Greedy++ remain
close to greedy, while ARS and random selection have larger residuals.
The separation persists as columns are added, although all methods remain
above the truncated-SVD reference. The gain factors are generally larger
for larger batches and decrease after the early selection steps, showing
a persistent but diminishing relative gain advantage.

\paragraph{CIFAR-10}
CIFAR-10 \cite{krizhevsky2009cifar} consists of $32\times32$ color images
in ten classes. We use the precomputed SimCLR archive supplied by the \mbox{GraphLearning} Python package \cite{graphlearning,chen2020simclr}.
No additional centering, normalization, or subsampling is applied.
Transposing the feature array gives $\Xb\in\mathbb R^{512\times50000}$,
so each selected column represents an image through its learned features.

\begin{figure}[htbp]
\centering
\begin{minipage}{0.48\textwidth}
\centering
\includegraphics[width=\linewidth]{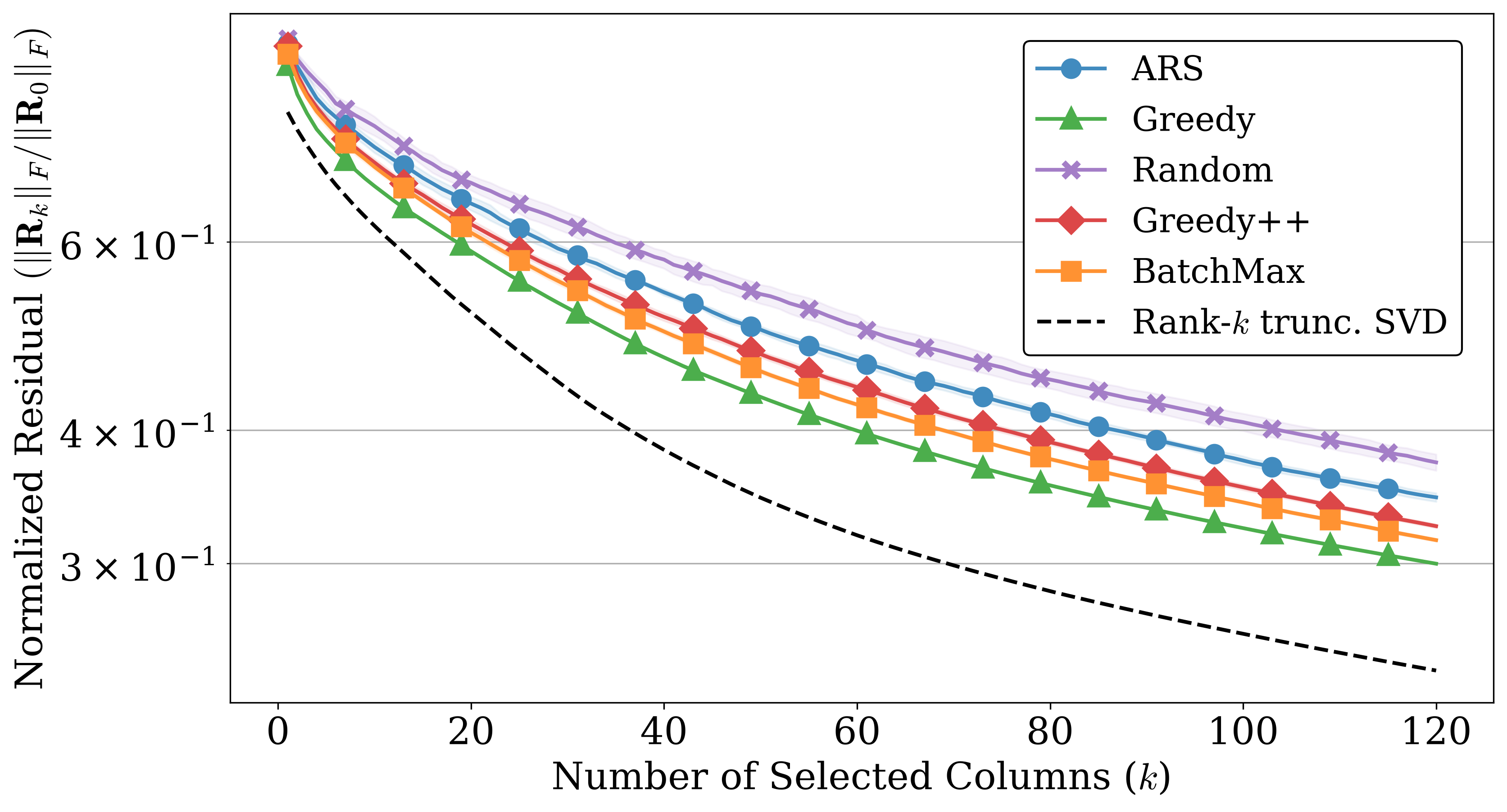}
\end{minipage}
\hfill
\begin{minipage}{0.48\textwidth}
\centering
\includegraphics[width=\linewidth]{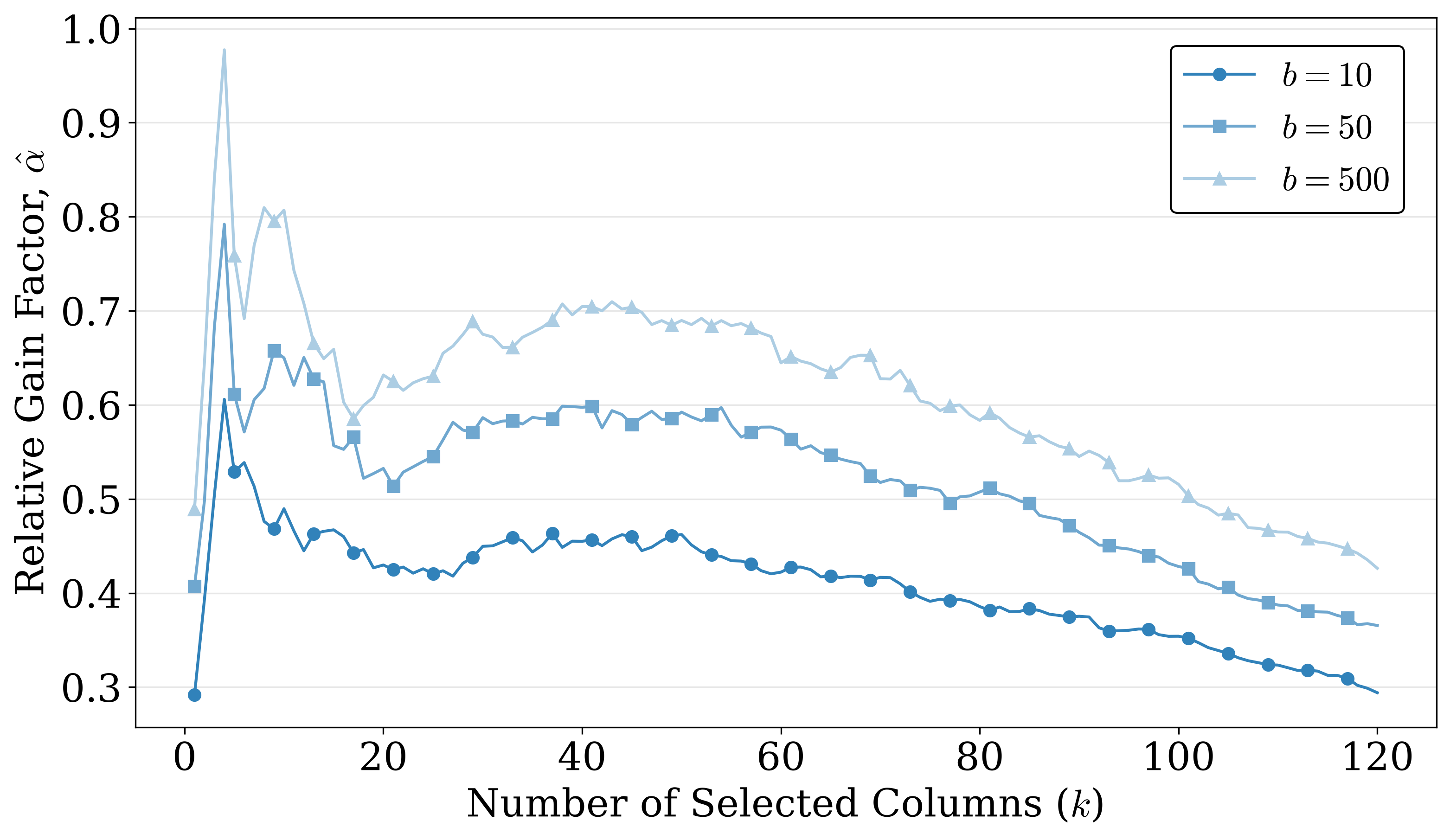}
\end{minipage}
\caption{Normalized residual error (left) and empirical gain estimates $\widehat{\alpha}$ for candidate batch sizes of $10$, $50$, and $500$ (right) on CIFAR-10. BatchMax achieves lower residuals than ARS and Greedy++, while greedy achieves the smallest residuals among the column-selection methods. Larger candidate batches generally yield larger empirical gain estimates $\widehat{\alpha}$, which remain positive throughout the experiment.}
\label{fig:cifar10}
\end{figure}

The left panel of \cref{fig:cifar10} shows the smallest residuals for
greedy, followed by BatchMax and Greedy++. BatchMax consistently improves
on ARS, while random selection gives the largest errors. In the gain-factor
panel, larger candidate batches generally produce larger values after the
initial fluctuations. The values tend to decrease with $k$, indicating
that the relative one-step advantage becomes smaller later in selection.

\paragraph{YearPredictionMSD}
We use all $515345$ songs in the YearPredictionMSD file
\cite{bertin2011yearprediction}, with $90$ audio features: $12$ timbre averages
and $78$ timbre covariance measurements. The year-label column is removed
and the feature array is transposed, without additional preprocessing,
giving $\Xb\in\mathbb R^{90\times515345}$. Each selected column represents
a song.

\begin{figure}[htbp]
\centering
\begin{minipage}{0.48\textwidth}
\centering
\includegraphics[width=\linewidth]{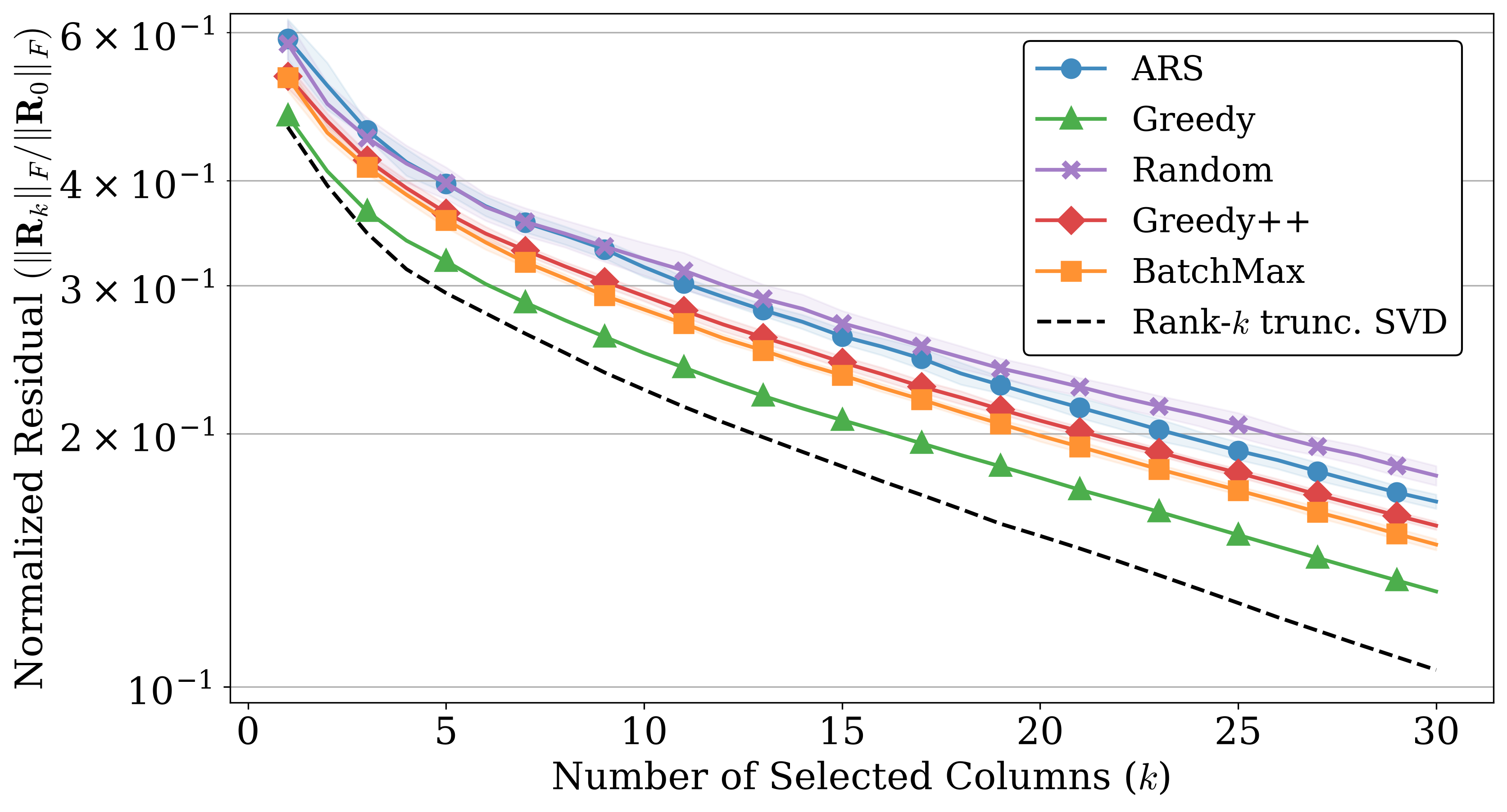}
\end{minipage}
\hfill
\begin{minipage}{0.48\textwidth}
\centering
\includegraphics[width=\linewidth]{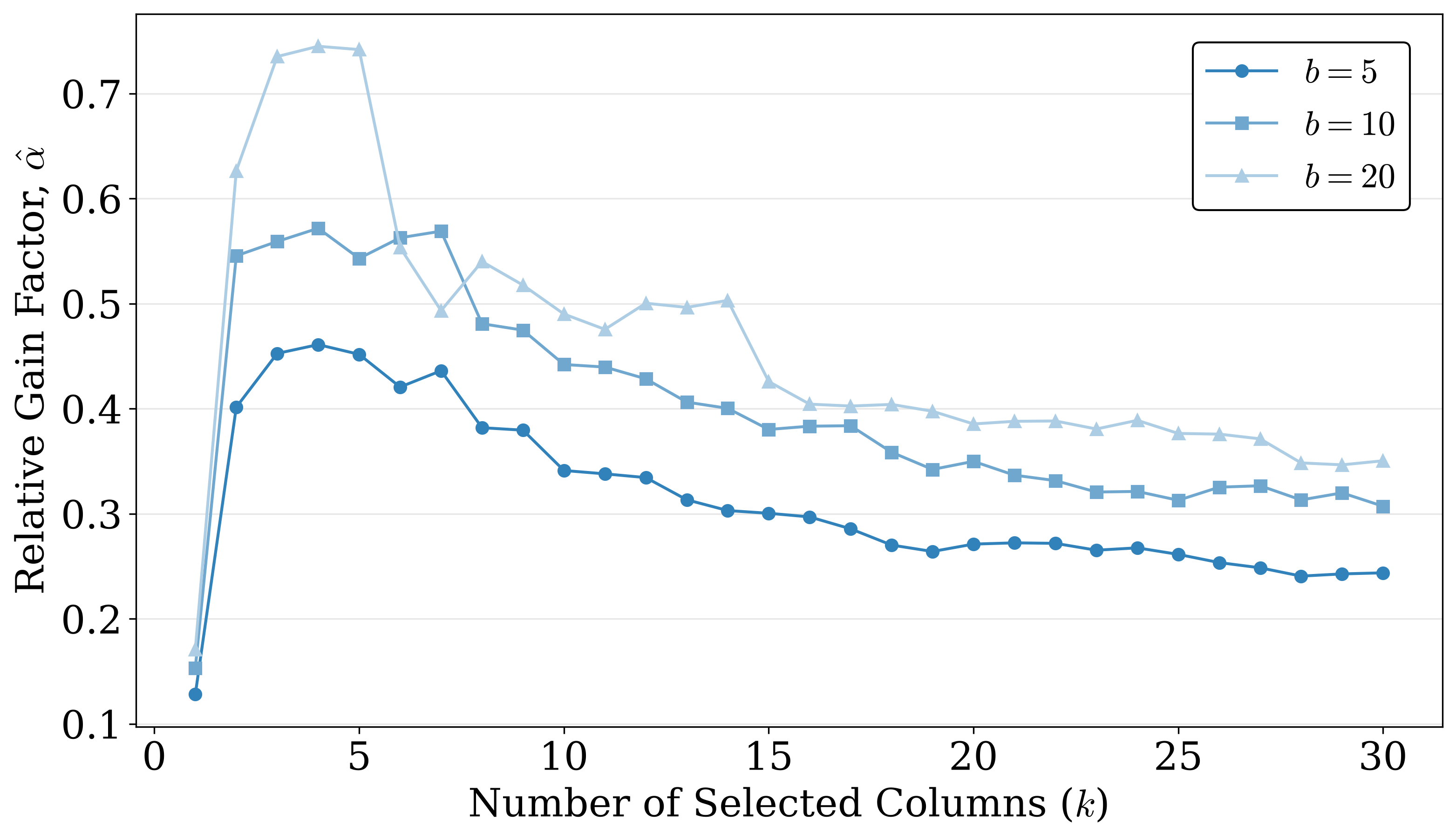}
\end{minipage}
\caption{YearPredictionMSD residual errors (left) and empirical BatchMax gain estimates $\widehat{\alpha}$ for $b=5,10,20$ (right). BatchMax and Greedy++ improve on ARS, but greedy achieves smaller residuals. The empirical gain factors remain positive, with larger batches generally providing a greater relative gain advantage.}
\label{fig:yearprediction}
\end{figure}

Greedy gives the smallest column-selection residuals in
\cref{fig:yearprediction}. The errors of BatchMax and Greedy++ are similar,
and both improve on ARS; random selection has the largest errors.
The visible gap between BatchMax
and greedy shows that the accuracy obtained from a small candidate batch
depends on the matrix. Larger batches generally give larger empirical
gain factors, which decline over the run but remain positive.

\subsection{Synthetic orthogonal tight-frame data}

To examine BatchMax within the orthogonal tight-frame model of
\cref{subsec:union-of-subspaces}, we construct a synthetic matrix
from tight frames in $20$ mutually orthogonal subspaces.
The first ten subspaces have dimension $1$ and contain one column
each; the remaining ten have dimension $10$ and contain $30$
columns each. The ambient dimension is $200$, giving
$\Xb\in\R^{200\times310}$ with rank $110$. The frame levels are
$\lambda_\ell=1000^{-(\ell-1)/19}$ for $1\leq\ell\leq20$, decreasing
geometrically from $1$ to $10^{-3}$.

The generator constructs a random orthonormal basis for the combined
subspaces and places a scaled equal-norm tight frame in each subspace,
using orthonormal rows of real Fourier modes with a random rotation and
column permutation. The dataset seed is $0$. Each block satisfies
\eqref{eqn:tight-frame-ell}, so this construction is an instance of the
exact model in \cref{subsec:union-of-subspaces}.

\begin{figure}[htbp]
\centering
\begin{minipage}{0.48\textwidth}
\centering
\includegraphics[width=\linewidth]{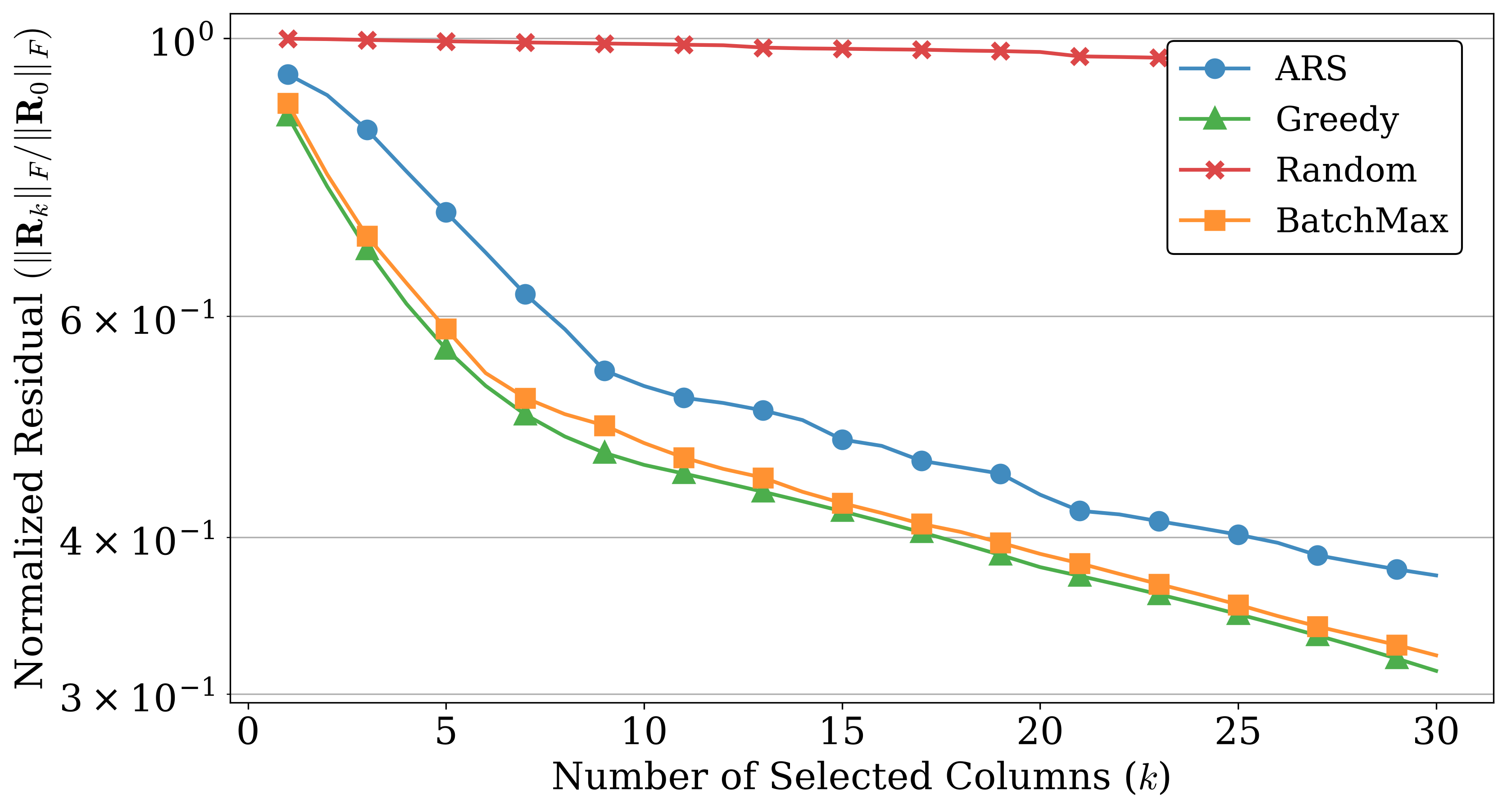}
\end{minipage}
\hfill
\begin{minipage}{0.48\textwidth}
\centering
\includegraphics[width=\linewidth]{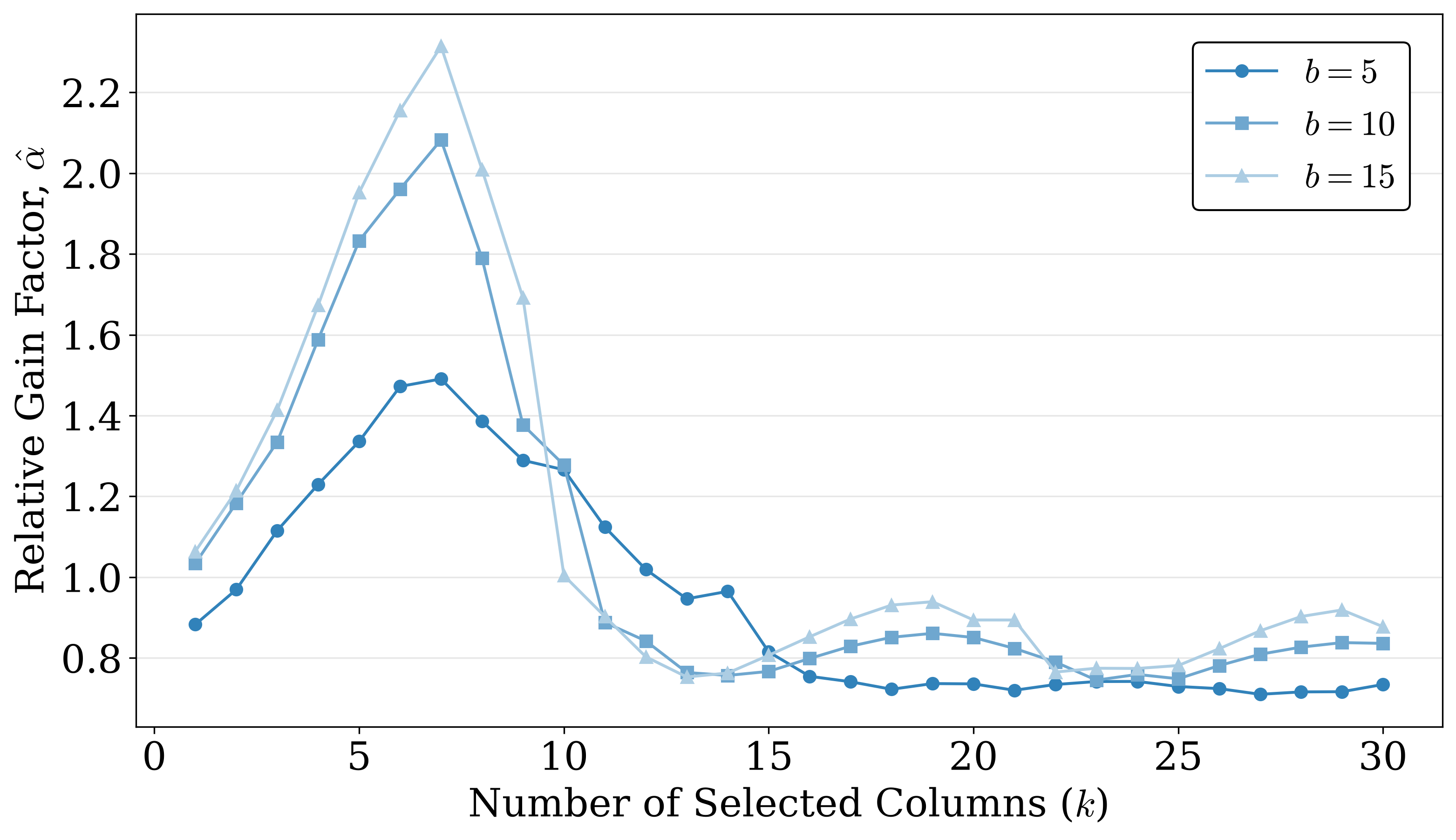}
\end{minipage}
\caption{Normalized residual error (left) and empirical gain estimates $\widehat{\alpha}$ (right) on the multiscale orthogonal tight-frame data. The residual comparison uses BatchMax with $b=5$; the gain-factor curves use $b=5,10,15$. BatchMax closely follows greedy and improves on ARS in the residual panel. The empirical gain factors remain positive for all three candidate counts.}
\label{fig:orthogonal_tubes}
\end{figure}

We perform $30$ selections. The residual panel of
\cref{fig:orthogonal_tubes} uses BatchMax with $b=5$; the gain-factor
panel compares $b=5,10,15$. Each randomized configuration uses ten seeds,
$0,\ldots,9$. Residual curves show the mean normalized norm error;
uncertainty shading is omitted in this figure. The gain factors use the
ratio-of-mean-gains estimate described in
\cref{subsec:experimental-setup}.

Greedy gives the smallest residual and BatchMax follows closely, both
improving on ARS. Random selection performs substantially worse. The
empirical gain factors remain positive for all three candidate counts.
Their values fluctuate, with larger candidate counts generally giving
larger factors. These observations illustrate candidate scoring within
the exact orthogonal tight-frame model.

\subsection{Runtime and Computational Scaling}\label{sub:runtimes}

We compare ARS, BatchMax, and greedy at a fixed budget of $k=100$
selected columns, with BatchMax using $b=6$. The column-dimension
experiment fixes $d=1{,}000$ and varies $n$ from $1{,}000$ to
$100{,}000$; the row-dimension experiment fixes $n=10{,}000$ and
varies $d$ from $250$ to $4{,}000$. Matrices have rank $200$ and
are generated from random orthonormal factors, with singular values
proportional to linearly spaced values from $1$ to $0.1$, scaled
so that $\|\Xb\|_F^2=n$.

\begin{table}[htbp]
\centering
\caption{Runtimes in seconds, reported as mean $\pm$ standard
deviation over 10 trials, and mean trial-wise runtime ratios
relative to ARS. The top panel varies $n$ with $d=1{,}000$,
and the bottom panel varies $d$ with $n=10{,}000$.}
\label{tab:runtimes}
\small
\setlength{\tabcolsep}{4pt}

\begin{tabular}{@{}rccccc@{}}
\toprule
& \multicolumn{3}{c}{Runtime (s)}
& \multicolumn{2}{c}{Runtime ratio} \\
\cmidrule(lr){2-4}\cmidrule(l){5-6}
$n$ & ARS & BatchMax & Greedy & BatchMax/ARS & Greedy/ARS \\
\midrule
$1{,}000$   & $0.132 \pm 0.011$ & $0.151 \pm 0.019$ & $1.000 \pm 0.028$ & $1.15$ & $7.65$ \\
$5{,}000$   & $0.583 \pm 0.027$ & $0.690 \pm 0.018$ & $5.11 \pm 0.18$   & $1.18$ & $8.78$ \\
$10{,}000$  & $1.180 \pm 0.025$ & $1.380 \pm 0.046$ & $10.60 \pm 0.38$  & $1.17$ & $8.99$ \\
$50{,}000$  & $7.1 \pm 1.1$     & $8.4 \pm 1.2$     & $54.6 \pm 3.0$    & $1.19$ & $7.82$ \\
$100{,}000$ & $16.40 \pm 0.78$  & $19.00 \pm 0.96$  & $117.0 \pm 2.3$   & $1.16$ & $7.17$ \\
\bottomrule
\end{tabular}

\par\medskip

\begin{tabular}{@{}rccccc@{}}
\toprule
& \multicolumn{3}{c}{Runtime (s)}
& \multicolumn{2}{c}{Runtime ratio} \\
\cmidrule(lr){2-4}\cmidrule(l){5-6}
$d$ & ARS & BatchMax & Greedy & BatchMax/ARS & Greedy/ARS \\
\midrule
$250$     & $0.382 \pm 0.029$ & $0.460 \pm 0.035$ & $1.570 \pm 0.073$ & $1.21$ & $4.13$ \\
$500$     & $0.726 \pm 0.085$ & $1.08 \pm 0.46$   & $4.30 \pm 0.41$   & $1.48$ & $5.98$ \\
$1{,}000$ & $1.180 \pm 0.025$ & $1.380 \pm 0.046$ & $10.60 \pm 0.38$  & $1.17$ & $8.99$ \\
$2{,}000$ & $2.74 \pm 0.21$   & $3.38 \pm 0.36$   & $40.3 \pm 1.1$    & $1.24$ & $14.80$ \\
$4{,}000$ & $6.61 \pm 0.27$   & $7.70 \pm 0.89$   & $156.0 \pm 3.1$   & $1.17$ & $23.70$ \\
\bottomrule
\end{tabular}
\end{table}

Each configuration uses $10$ independently seeded matrices, shared
across methods within each trial. Method execution order is randomized,
and timings follow an untimed warm-up with BLAS restricted to one
thread. Timing includes residual initialization, selection, scoring,
and projection updates, but excludes matrix generation, diagnostic
histories, and final validation. Every run completes $100$ distinct,
non-skipped updates. \Cref{tab:runtimes} reports mean runtimes
$\pm$ standard deviations and mean paired trial-wise ratios relative
to ARS. The configuration shared by both panels is measured once.

As $n$ increases, BatchMax takes consistently $15$--$19\%$ longer
than ARS, while greedy takes approximately $7.2$--$9.0$ times as
long. Runtimes grow roughly in proportion to $n$, with departures
at the largest sizes. Increasing $d$ produces a stronger separation:
the greedy/ARS ratio rises from $4.13$ to $23.70$. BatchMax remains
within $17$--$24\%$ of ARS in this sweep except at $d=500$, where
its overhead is $48\%$ and its timings show greater variability.

These results show that a small candidate batch adds modest runtime
overhead to ARS across the tested sizes, while greedy becomes
substantially more expensive as the row dimension increases.
Together with the preceding accuracy experiments, they illustrate
BatchMax's computational tradeoff between inexpensive sampling
and more extensive candidate evaluation. These observations concern
the tested implementation and matrix family rather than asymptotic
complexity guarantees.

\section{Conclusion}
BatchMax combines residual-weighted sampling with greedy scoring
of a small candidate batch. Its expected one-step gain is at least
that of ARS at every common state. Deterministic lower bounds on
averaged gain factors yield a sufficient expected-error iteration
budget, with positive bounds strengthening the corresponding ARS
bound obtained from the same drift argument.

For mutually orthogonal tight frames, persistent gain levels allow
an explicit sufficient batch size for strictly smaller expected
squared Frobenius error than ARS after the same number of selections
at a level-boundary target rank. The two-step counterexample
clarifies the role of this structure: a larger immediate gain
alone need not produce a better final approximation.

The accuracy experiments show that BatchMax approaches greedy
selection on several datasets and outperforms it on Interactions.
Separate scaling experiments demonstrate modest runtime overhead
relative to ARS in the tested implementation, while the relative
cost of greedy increases substantially with the row dimension.
These results support small-batch scoring as a useful way to
balance approximation quality and computational cost.

Several directions could make this tradeoff more predictive.
Relating averaged gain factors to measurable properties of residual
geometry would identify matrix classes with stronger error guarantees.
Extending the structured analysis to nearly orthogonal, approximately
tight frames would quantify how robust the fixed-budget improvement
is to departures from the exact model. A complementary algorithmic
direction is to adapt batch sizes using observed gain variation
and candidate-evaluation costs, and assess these policies under
a fixed runtime budget. The resulting challenge is to determine
when additional computation spent choosing the next column yields
a worthwhile improvement in the final approximation.

\section*{AI Usage Statement}
GitHub Copilot (GitHub) was used to help refine, organize, and review our existing codebase for the
numerical experiments. The authors reviewed the suggestions and changes and take responsibility for the final code and its use in this research. ChatGPT 6-Sol was used to brainstorm conditions for improved expected-error
bounds through the gain factors $\alpha_k$ and manuscript
organization, grammar, and proofreading, including
suggested revisions to statements and proofs. The authors retain
responsibility for the final mathematical arguments, experimental results,
and citations.

\bibliographystyle{siamplain}
\bibliography{references}

\appendix 

\section{Integral bounds for the BatchMax count estimate}\label{app:integral-bounds}

The analysis in \cref{subsec:union-of-subspaces} bounds the expected number
of selections from below the target spectral level by a finite sum of
decreasing powers. The following lemma gives the two estimates used there.
The first yields the simple batch-size condition in
\eqref{eqn:cond-b-orthog-tightframe}; the second gives the alternative
condition involving the exponentially decreasing factor $(1+a)^{-b}$.
In that application, $a=\lambda_J/B_0$ and $r$ is the target rank.

\begin{lemma}[Integral bounds]\label{lemma:integral-bound}
Let $a>0$ and let $r\geq2$ be an integer. For every real $b\geq2$,
\begin{equation}\label{eqn:integral-bound-both}
\sum_{t=1}^r(1+at)^{-b}
<\min\left\{\frac1{a(b-1)},(1+a)^{-b}\kappa_r(a)\right\},
\quad \kappa_r(a)=1+(r-1)\frac{1+a}{1+ar}.
\end{equation}
The first bound alone holds for all real $b>1$ and integers $r\geq1$.
\end{lemma}
\begin{proof}
Set $g(t)=(1+at)^{-b}$. For the first estimate, strict decrease on each
unit interval gives
\[
\sum_{t=1}^r g(t)<\int_0^r g(t)\,dt
=\frac{1-(1+ar)^{1-b}}{a(b-1)}<\frac1{a(b-1)}.
\]
This argument uses only $b>1$ and $r\geq1$, so it also proves the last
sentence of the lemma.

For the second estimate, separate $g(1)$ and compare the remaining terms
with the integral over $[1,r]$. On this interval,
$0<(1+a)/(1+at)\leq1$, so raising this ratio to a power $b\geq2$
gives at most its square. Thus
\begin{align*}
\sum_{t=1}^r g(t)
&<g(1)+\int_1^r g(t)\,dt\\
&=(1+a)^{-b}\left[1+\int_1^r
\left(\frac{1+a}{1+at}\right)^b dt\right]\\
&\leq(1+a)^{-b}\left[1+\int_1^r
\left(\frac{1+a}{1+at}\right)^2 dt\right]\\
&=(1+a)^{-b}\left[1+\frac{(1+a)^2}{a}
\left(\frac1{1+a}-\frac1{1+ar}\right)\right]\\
&=(1+a)^{-b}\left[1+(r-1)\frac{1+a}{1+ar}\right].
\end{align*}
The first comparison is strict because $r\geq2$: at least one term
after $g(1)$ is compared with a strictly larger integral over a unit
interval. The last expression is $(1+a)^{-b}\kappa_r(a)$, as defined in the
statement.
\end{proof}

When $r=1$, the sum consists of the single term $(1+a)^{-b}$. The first
estimate still applies. In the second expression, the factor multiplying
$(1+a)^{-b}$ reduces to one, so that comparison becomes an equality.
This is the separate case used in the main-text analysis.

\section{Details of the two-step counterexample}\label{app:failure-mode-details}

We provide the residual calculations and conditional probabilities used
in \cref{subsec:failure-greedy}. Throughout this appendix, $\Xb$ is the
three-by-four matrix defined there, and $0<\varepsilon<1/\sqrt{2}$ is
its local parameter. For a selected index set $\Scal$, write
$\Rb(\Scal)=(\Ib-\Proj_{\Scal})\Xb$, where $\Proj_{\Scal}$ is the orthoprojector onto the selected
column span. As in the main text, $\Rb_j$ denotes the residual after
$j$ selections.

We first verify the residual errors and the resulting greedy choices.
We then compute the single-draw probabilities $\rho_0,\rho_1,\rho_3$ that determine
the two-step BatchMax outcome probabilities.

\subsection{Residuals and greedy choices}\label{app:counterexample-residuals}

\paragraph{Residuals for the final pairs}
There are three pair types: $\{1,2\}$, $\{3,4\}$, and the mixed pairs.
For $\{1,2\}$, projection removes the first two coordinates. The span of
columns $3$ and $4$ is generated by $(1,1,0)^\top$ and $(0,0,1)^\top$.
For the representative mixed pair $\{2,3\}$, the orthogonal complement
of the selected span is generated by $(\varepsilon,0,-1)^\top$.
Projecting each column onto the appropriate orthogonal complement gives

\begin{align*}
\Rb(\{1,2\}) &=
\begin{bmatrix}
0 & 0 & 0 & 0 \\
0 & 0 & 0 & 0 \\
0 & 0 & \varepsilon^2 & -\varepsilon^2
\end{bmatrix}, \\[4pt]
\Rb(\{2,3\}) &= \frac{1}{1+\varepsilon^2}
\begin{bmatrix}
\varepsilon^2 & 0 & 0 & 2\varepsilon^3 \\
0 & 0 & 0 & 0 \\
-\varepsilon & 0 & 0 & -2\varepsilon^2
\end{bmatrix}, \\[4pt]
\Rb(\{3,4\}) &= \frac12
\begin{bmatrix}
1 & -1 & 0 & 0 \\
-1 & 1 & 0 & 0 \\
0 & 0 & 0 & 0
\end{bmatrix}.
\end{align*}

By symmetry, all four mixed pairs have the same squared Frobenius residual. Swapping rows $1$ and $2$ together with columns $1$ and $2$ leaves $\Xb$ unchanged and maps the pair $\{2,3\}$ to $\{1,3\}$. Negating the third row and swapping columns $3$ and $4$ also leaves $\Xb$ unchanged and maps $\{2,3\}$ to $\{2,4\}$. Composing the two operations gives $\{1,4\}$. Since these operations preserve the Frobenius norm of the residual, every mixed pair has squared residual $M=(\varepsilon^2+4\varepsilon^4)/(1+\varepsilon^2)$.

\paragraph{First-step residuals}
Let $\bx_j$ be column $j$ of $\Xb$. If column $j$ is selected first, denote
the resulting residual by $\Rb_1^{(j)}$. The subscript counts selections,
whereas the superscript identifies the selected column. Since each
$\bx_j$ is nonzero, the one-column projection formula gives
\begin{equation}\label{eq:counterexample-first-step}
\Rb_1^{(j)}=\Rb(\{j\})
=\left(\Ib-\frac{\bx_j\bx_j^\top}{\|\bx_j\|_2^2}\right)\Xb,
\qquad j\in\{1,2,3,4\}.
\end{equation}
Applying this identity to the four columns gives

\begin{align*}
\Rb_1^{(1)} &=
\begin{bmatrix}
0 & 0 & 0 & 0 \\
0 & 1 & \varepsilon & \varepsilon \\
0 & 0 & \varepsilon^2 & -\varepsilon^2
\end{bmatrix}, \\[4pt]
\Rb_1^{(2)} &=
\begin{bmatrix}
1 & 0 & \varepsilon & \varepsilon \\
0 & 0 & 0 & 0 \\
0 & 0 & \varepsilon^2 & -\varepsilon^2
\end{bmatrix}, \\[4pt]
\Rb_1^{(3)} &= \frac{1}{2+\varepsilon^2}
\begin{bmatrix}
1+\varepsilon^2 & -1 & 0 & 2\varepsilon^3 \\
-1 & 1+\varepsilon^2 & 0 & 2\varepsilon^3 \\
-\varepsilon & -\varepsilon & 0 & -4\varepsilon^2
\end{bmatrix}, \\[4pt]
\Rb_1^{(4)} &= \frac{1}{2+\varepsilon^2}
\begin{bmatrix}
1+\varepsilon^2 & -1 & 2\varepsilon^3 & 0 \\
-1 & 1+\varepsilon^2 & 2\varepsilon^3 & 0 \\
\varepsilon & \varepsilon & 4\varepsilon^2 & 0
\end{bmatrix}.
\end{align*}

Summing the squared entries gives the two distinct first-step errors:

\begin{align*}
\norm{\Rb_1^{(1)}}_F^2=\norm{\Rb_1^{(2)}}_F^2
&=1+2\varepsilon^2+2\varepsilon^4,\\
\norm{\Rb_1^{(3)}}_F^2=\norm{\Rb_1^{(4)}}_F^2
&=\frac{2+2\varepsilon^2+8\varepsilon^4}{2+\varepsilon^2}.
\end{align*}

These two errors determine the group from which greedy makes its first
selection:

\[
\norm{\Rb_1^{(1)}}_F^2-\norm{\Rb_1^{(3)}}_F^2
=\frac{3\varepsilon^2-2\varepsilon^4+2\varepsilon^6}
{2+\varepsilon^2}
=\frac{\varepsilon^2\bigl(2(\varepsilon^2-\tfrac12)^2+
\tfrac52\bigr)}{2+\varepsilon^2}>0.
\]

Thus $\norm{\Rb_1^{(1)}}_F^2>\norm{\Rb_1^{(3)}}_F^2$; by symmetry, the
same strict comparison holds between either column in $\{1,2\}$ and
either column in $\{3,4\}$. Greedy therefore selects column $3$ or $4$
first. After that choice, a mixed pair has error $M<1$, while completing
$\{3,4\}$ has error $1$. These are the choices described in
\cref{subsec:failure-greedy}.

\subsection{BatchMax transition probabilities}\label{app:counterexample-probabilities}

Each of $\rho_0,\rho_1,\rho_3$ below refers to one draw from the ARS law at a specified
state. BatchMax draws $b$ candidates independently with replacement.
Consequently, the probability that all candidates lie in a specified
group is the corresponding single-draw probability raised to the power $b$.

\paragraph{First-step probabilities}
The squared column norms of $\Xb$ are $1,1,2\varepsilon^2+\varepsilon^4,2\varepsilon^2+\varepsilon^4$. Since $\norm{\Xb}_F^2=2(1+\varepsilon^2)^2$, one draw belongs to $\{1,2\}$ with probability

\[
\rho_0=\frac{1}{(1+\varepsilon^2)^2}.
\]

The strict first-step error comparison shows that BatchMax selects from
$\{3,4\}$ whenever a candidate belongs to that group. It selects from
$\{1,2\}$ precisely when all $b$ candidates belong to $\{1,2\}$.
The probabilities of these first-selection events are therefore $\rho_0^b$
and $1-\rho_0^b$, respectively.

\paragraph{Second step after selecting column 1 or 2}
By symmetry, it suffices to condition on column $1$ being selected first.
The matrix $\Rb_1^{(1)}$ above has squared residual column norms
$0,1,\varepsilon^2+\varepsilon^4,\varepsilon^2+\varepsilon^4$.
Normalizing these weights, the conditional probability that one ARS draw
misses column $2$ is

\[
\rho_1=\frac{2(\varepsilon^2+\varepsilon^4)}
{1+2\varepsilon^2+2\varepsilon^4}.
\]

Adding column $2$ gives the optimal-pair error $2\varepsilon^4$, whereas
adding column $3$ or $4$ gives the larger error $M$. Thus BatchMax selects
column $2$ whenever it appears among the candidates. Conditional on the
first selection, the probabilities of completing $\{1,2\}$ and forming
a mixed pair are $1-\rho_1^b$ and $\rho_1^b$, respectively. The same probabilities
hold after selecting column $2$ first, with columns $1$ and $2$ interchanged.

\paragraph{Second step after selecting column 3 or 4}
Similarly, condition on column $3$ being selected first. The matrix
$\Rb_1^{(3)}$ gives the squared residual column norms

\[
\frac{1+\varepsilon^2}{2+\varepsilon^2},\qquad
\frac{1+\varepsilon^2}{2+\varepsilon^2},\qquad
0,\qquad
\frac{8\varepsilon^4}{2+\varepsilon^2}.
\]

Normalizing by their sum gives the conditional probability that one
ARS draw selects column $4$:

\[
\rho_3=\frac{8\varepsilon^4}{2+2\varepsilon^2+8\varepsilon^4}.
\]

Adding column $1$ or $2$ gives the mixed-pair error $M<1$, whereas adding
column $4$ gives error $1$. Hence BatchMax chooses column $4$ only if all
$b$ candidates are column $4$. The conditional probabilities of forming
$\{3,4\}$ and a mixed pair are $\rho_3^b$ and $1-\rho_3^b$, respectively.
Symmetry gives the same probabilities after selecting column $4$ first.

Combining these conditional outcomes with the first-selection
probabilities $\rho_0^b$ and $1-\rho_0^b$ gives the final-pair probabilities in
\cref{subsec:failure-greedy}. A mixed pair can be reached from either
first-selection group, so its two contributions are added. Ties within
a group do not affect these grouped probabilities.

Expanding the exact two-step expectation in
\cref{subsec:failure-greedy} for $b=1$ (ARS) and $b=2$ gives, as
$\varepsilon\downarrow0$,
\begin{equation}\label{eq:counterexample-small-b}
\begin{aligned}
\E_{b=1}[\|\Rb_2\|_F^2]
&=6\varepsilon^4+3\varepsilon^6+O(\varepsilon^8),\\
\E_{b=2}[\|\Rb_2\|_F^2]
&=6\varepsilon^4-2\varepsilon^6+O(\varepsilon^8).
\end{aligned}
\end{equation}
Their difference is $5\varepsilon^6+O(\varepsilon^8)$, proving the
stated strict improvement for $b=2$ when $\varepsilon>0$ is sufficiently small.

\end{document}